\PassOptionsToPackage{table}{xcolor}
\documentclass{article}
\usepackage[submission]{colm2026_conference}

\usepackage{hyperref}
\usepackage{url}
\usepackage{booktabs}
\usepackage{lineno}
\usepackage{color}
\usepackage{tcolorbox}
\usepackage{caption}
\usepackage{subcaption}
\usepackage{amssymb}
\usepackage[T1]{fontenc}
\tcbuselibrary{skins}

\usepackage{xcolor}
\usepackage{graphicx}
\usepackage{tabularx}
\usepackage{amsmath}
\usepackage[capitalize]{cleveref}
\usepackage{arydshln}
\usepackage{mathtools}
\usepackage{multirow}
\usepackage{lmodern}
\usepackage{setspace}
\usepackage{wrapfig}
\usepackage{adjustbox}
\usepackage{comment}
\usepackage{enumitem}
\hypersetup{colorlinks,linkcolor={blue},citecolor={blue},urlcolor={blue}}

\definecolor{absgray}{RGB}{242,243,245}
\definecolor{metablue}{RGB}{0,102,204}
\newcommand{\myalg}{\textup{\textsc{SciGround}}}

\newcommand{\customabstractpage}{
\begin{tcolorbox}[
    enhanced,
    colback=absgray,
    colframe=absgray,
    boxrule=0pt,
    arc=8pt,
    left=3mm,
    right=3mm,
    top=3mm,
    bottom=3mm
]

{\Large\bfseries
Right Answer, Wrong Chain: Aligning Scientific Inference in Document Visual Question Answering
\par}

\vspace{3mm}

Seunghwan Bang$^{1,*}$, Jisu Shin$^{1,*}$, Taewon Yun$^{1}$, Kyungmin Choi$^{2}$, Sundong Kim$^{2}$, Xiaoxiao Li$^{3}$, Hwanjun Song$^{1,4,\dagger}$\par

\vspace{1mm}

$^{1}$KAIST, $^{2}$GIST, $^{3}$UBC, $^{4}$Cluvion \par
\vspace{4mm}

\noindent
 Reliable answers about a scientific paper rest on a scientific inference chain, in which a model observes the right regions, reasons over what they show, and concludes. Yet region-level evidence and free-form reasoning over dense pages are hard to verify, so models for scientific document visual question answering (DocVQA) are optimized for the answer alone and often reach the right answer through a wrong chain. We propose \myalg{}, which aligns training with this chain by making it verifiable, learnable, and credited in its order. Verifiable chain supervision pairs each question with evidence regions, a region-linked rubric, and a reference answer, so every component of a sampled response can be checked on its own. An observation-gated reward credits reasoning and conclusion only when the cited regions are correct. Because such a reward is rarely earned at first, hinted rollout injection lets the policy regenerate a response under a hint that reveals only where to look, and per-component constraints keep each component from regressing. On three scientific DocVQA benchmarks, \myalg{} achieves 47.5\% chain accuracy on average with a compact 9B open-source backbone, outperforming the best proprietary model, GPT-6.1 Terra, at 42.1\%.

\vspace{4mm}

\noindent
\begin{minipage}[t]{0.65\textwidth}
{\small
\textbf{Date:} Dec 2, 2026 \par
\textbf{Correspondence:} Hwanjun Song at {\color{metablue}\href{mailto:songhwanjun@kaist.ac.kr}{songhwanjun@kaist.ac.kr}} \par
\textbf{First Author:} \\
Seunghwan Bang at {\color{metablue}\href{mailto:sh.bang@kaist.ac.kr}{sh.bang@kaist.ac.kr}} \\ Jisu Shin at {\color{metablue}\href{mailto:jisu3389@kaist.ac.kr}{jisu3389@kaist.ac.kr}}\par
}
\end{minipage}
\hfill
\begin{minipage}[t]{0.27\textwidth}
\vspace*{-0.1cm}
\raggedleft
\includegraphics[width=1.0\linewidth]{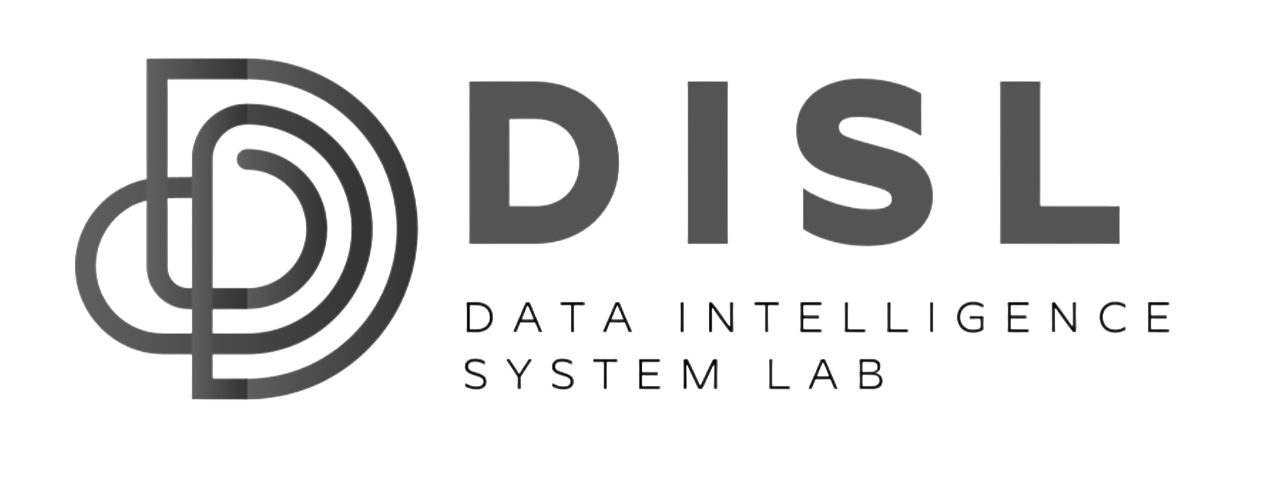}
\end{minipage}

\end{tcolorbox}
}

\begin{document}

\thispagestyle{empty}

\vspace*{-1.3cm}
\customabstractpage

\section{Introduction}
\label{sec:intro}

\begin{wrapfigure}{r}{0.45\textwidth}
  \centering
  \vspace{-0.4cm}
  \includegraphics[width=\linewidth]{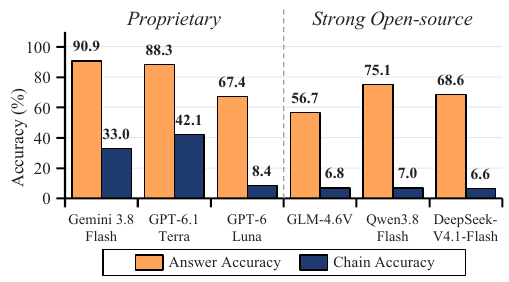}
  \vspace*{-0.6cm}
  \caption{Answer accuracy overstates reliability. Answer accuracy and chain accuracy (observation, reasoning, and conclusion all correct) of proprietary and open-source VLMs, averaged across our held-out test set, SciEGQA~\citep{yu2025sciegqa}, and CiteVQA~\citep{ma2026citevqa}.}
  \label{fig:gap}
  \vspace{-0.2cm}
\end{wrapfigure}
Researchers are increasingly relying on AI assistants to answer questions about scientific papers~\citep{chen2026scimdr, liu2026littraceqa}. In this use, an answer is only as useful as it is verifiable, and recent benchmarks accordingly require a model to show the evidence in the paper that supports what it says~\citep{yu2025sciegqa, ma2026citevqa, pramanick2024spiqa, liu2026littraceqa}. Much of that evidence is not running text. It often lies in a figure, a table, or an equation and may sit pages away from the sentence that refers to it. Pipelines that first transcribe each page with optical character recognition (OCR) and then reason over the text alone keep only part of this content~\citep{yu2025visrag, most2025lost}, as layout and reading order are flattened unless they are encoded separately~\citep{wang2024docllm} and figures, charts, and formulas cannot be faithfully rendered as text at all. Scientific document visual question answering (DocVQA) therefore treats each page as an image and relies on vision-language models (VLMs) that visually read the page directly and can explicitly cite~\citep{yu2025sciegqa, ma2026citevqa, xueguang2025visa} a bounding box (bbox) on the page, the region that supports their answer.

\begin{figure}[t]
    \centering
    \includegraphics[width=\textwidth]{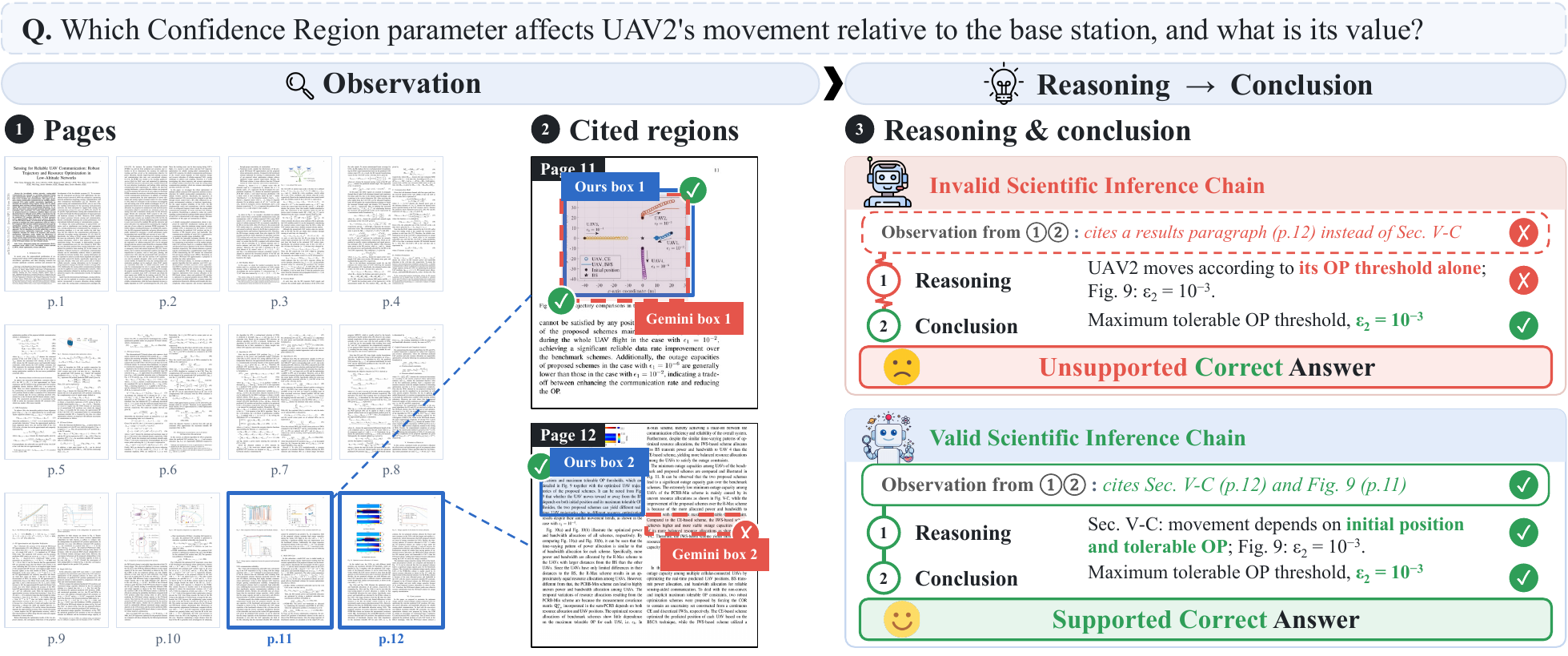}
    \vspace*{-0.7cm}
    \caption{Comparison of scientific inference chains behind the same answer. Gemini 3.8 Flash (top) and SciGround (bottom) both conclude correctly. Gemini (red boxes) cites a results paragraph instead of the section the question depends on, so its reasoning is unsupported, whereas SciGround (blue boxes) cites both evidence regions and reasons over each, forming a valid scientific inference chain.}
    \label{fig:fig1}
    \vspace*{-0.2cm}
\end{figure}

Citing a region, however, does not guarantee that the answer rests on it. A scientific conclusion is accepted on the strength of its evidence and the reasoning that connects the two, yet current models frequently answer correctly while citing regions that do not support the answer~\citep{ma2026citevqa,de2026docattribench} or reasoning in ways that do not match the visual input~\citep{kancheti2026faithful,li2026palmr}. As Figure~\ref{fig:gap} shows, even strong proprietary and open-source models answer correctly far more often than they back the answer with a correct citation and reasoning. We thus view the whole response, not the answer alone, as a \textbf{scientific inference chain}. The chain starts from an \emph{observation}, the pages and regions to which the model attributes its answer. It proceeds through the \emph{reasoning} over what those regions show, and ends in the \emph{conclusion}, the final answer. Hence, a chain is ``valid" when all three components are correct and linked, so that the reasoning draws on observed regions and the conclusion follows from the reasoning, as at the bottom of Figure \ref{fig:fig1}, in contrast to the response at the top, reaching the same answer via an invalid chain.

Existing work handles the components of this chain separately or only coarsely, whereas we treat the chain \emph{as a whole}. Most methods are optimized for the answer alone~\citep{duan2025docopilot, nacson2025docvlm}, mark evidence only at the level of a page~\citep{chen2025svrag, xiong2026docr1, yan2026docseeker}, or score regions and answer without the reasoning between them~\citep{yu2025sciegqa, ma2026citevqa}. Two obstacles stand behind this practice. First, \emph{free-form} reasoning over dense pages cannot be checked directly, so supervision falls back on what is easy to verify, which is the final answer and a coarse page-level location. Second, a reward that demands a fully correct chain is rarely earned in on-policy reinforcement learning, where a policy learns only from its own rollouts~\citep{he2026advantage,nie2026gradient}, so separate per-component rewards are simply summed instead~\citep{xiong2026docr1,yan2026docseeker}, which lets the answer be learned through \emph{shortcuts} unrelated to the cited regions.

To close this gap, we propose \textbf{\myalg{}}, which is a framework that aligns the scientific inference chain by removing both obstacles. For the first, we construct \emph{Verifiable Chain Supervision}, which turns each component of the chain into one that can be verified. Each example pairs evidence bboxes, against which an observation is checked by overlap, with a rubric~\citep{gunjal2026rubrics} of atomic items that state what must be read from each region and how the reasoning leads to the conclusion, so that free-form reasoning is judged item by item rather than solely at the outcome-level. Supervision of this form supports both supervised fine-tuning (SFT), as a complete reference chain to imitate, and reinforcement learning (RL), where every sampled response can be verified along the entire chain, from the regions it cites through its reasoning to its conclusion. For the second obstacle, we introduce \emph{Hinted Rollout Injection}. A chain-level reward is sparse under on-policy RL, and when no rollout for a question earns it, we regenerate one with a ``hint." Unlike hints that give away part of the solution~\citep{huang2025boosting}, we name only the pages and modality types to look at, which keeps the injected rollout close to the policy's own output distribution.

To complement the rollout injection, we further propose an \emph{Observation-Gated Reward}, which credits reasoning and conclusion only when all evidence regions are localized. Injection supplies chains with a correct observation, and the gate ensures that only such chains are reinforced. The reward is later extended with consistency rewards that align the links between components, and per-component constraints keep the accuracy already reached on one component from being lost while another improves.

We evaluate \myalg{} on three scientific DocVQA benchmarks: our held-out test set, SciEGQA~\citep{yu2025sciegqa}, and CiteVQA~\citep{ma2026citevqa}, with answer accuracy and \emph{chain accuracy}, which credits a response only when its observation, reasoning, and answer are all correct. We compare against six strong VLMs, three proprietary and three open-source, to test whether a correct answer implies a valid chain in the strongest models, and against the rewards of four recent RL methods under the same setting, to assess the effect of our design. Our contributions are summarized as follows:

\smallskip
\noindent
(1) We formulate the response as a scientific inference chain and construct verifiable chain supervision that makes each component checkable in both training and evaluation.

\smallskip
\noindent
(2) We introduce hinted rollout injection, which keeps a sparse chain-level reward learnable under on-policy RL, with an observation-gated reward and per-component constraints that follow the order of the chain.

\smallskip
\noindent
(3) We reveal that answer accuracy overstates reliability, as even GPT-6.1 Terra, the proprietary model with the highest chain accuracy, achieves only 42.1\% chain accuracy on average, whereas \myalg{} reaches 47.5\% with a compact open-source backbone, Qwen3.5-9B.

\section{Related Work}
\label{sec:relwork}

\textbf{Scientific Document VQA.~~}
Reliable answers about a research paper rest on a complete scientific inference chain, in which the model observes the right pages and regions, reasons over what they show, and concludes. Yet, existing benchmarks and datasets verify only part of it. Figure-level resources such as ChartQA~\citep{masry2022chartqa}, ArxivQA~\citep{li2024arxivqa}, and CharXiv~\citep{wang2024charxiv} present a single figure and check the conclusion alone. Recent benchmarks add the observation at different levels of granularity. VISA~\citep{xueguang2025visa} and DocAttriBench~\citep{de2026docattribench} evaluate region-level grounding in single-page documents, while SciEGQA~\citep{yu2025sciegqa} and CiteVQA~\citep{ma2026citevqa} extend it to multi-page documents. MMLongBench-Doc~\citep{yubo2024mmlong} provides page-level evidence supervision for multi-page documents. LitTraceQA~\citep{liu2026littraceqa} scores retrieval, grounding, and answering separately, and SciMDR~\citep{chen2026scimdr} provides chain-of-thought rationales as targets to imitate rather than as criteria for checking a sampled response.

We instead make every component of the chain verifiable for a paper input by grounding the observation through evidence regions, reasoning through a rubric linked to these regions, and the conclusion through a reference answer.

\smallskip
\noindent
\textbf{RL beyond Answer Correctness.~~}
Reinforcement Learning with Verifiable Rewards (RLVR), commonly optimized through Group Relative Policy Optimization (GRPO)~\citep{shao2024deepseekmath}, elicits reasoning in LLMs~\citep{guo2025deepseek, wen2026reinforcement} and VLMs~\citep{huang2026visionr, shen2025vlm}, yet answer-focused rewards do not verify whether correct answers are supported by the cited evidence~\citep{de2026docattribench,ma2026citevqa}. Outside document understanding, work on general visual and textual reasoning makes the reward sensitive to the process. H-GRPO~\citep{peh2026h} aligns grounded reasoning steps through permutation-invariant matching, and Faithful GRPO (FGRPO)~\citep{kancheti2026faithful} enforces visual grounding and logical consistency through constraints. Rubrics as Rewards~\citep{gunjal2026rubrics} carries RLVR to open-ended text domains by scoring a response against an instance-specific rubric. Because stricter rewards are earned less often, Hint-GRPO~\citep{huang2025boosting} completes failed rollouts from the first steps of the reference solution, and LUFFY~\citep{yan2025luffy} mixes in traces from a stronger model.

In document understanding, DocSeeker~\citep{yan2026docseeker} rewards the cited pages along with the answer but verifies neither regions nor reasoning, and LAT~\citep{liu2026look} rewards consistency between reasoning steps and their attributed image regions, conditional on correct answers. None conditions the answer reward on verified region-level evidence, so it can still reward a correct answer without supporting evidence, whereas rewarding the whole chain would close this shortcut but is rarely earned on-policy~\citep{he2026advantage,nie2026gradient}. To our knowledge, \myalg{} is the first RL framework for scientific DocVQA that verifies cited regions, rubric-based reasoning, and the answer, credits them in the order of the chain, and stays learnable through hinted rollouts.

\section{SciGround Method}
\label{sec:method}

\begin{figure}[t]
    \centering
    \includegraphics[width=\textwidth]{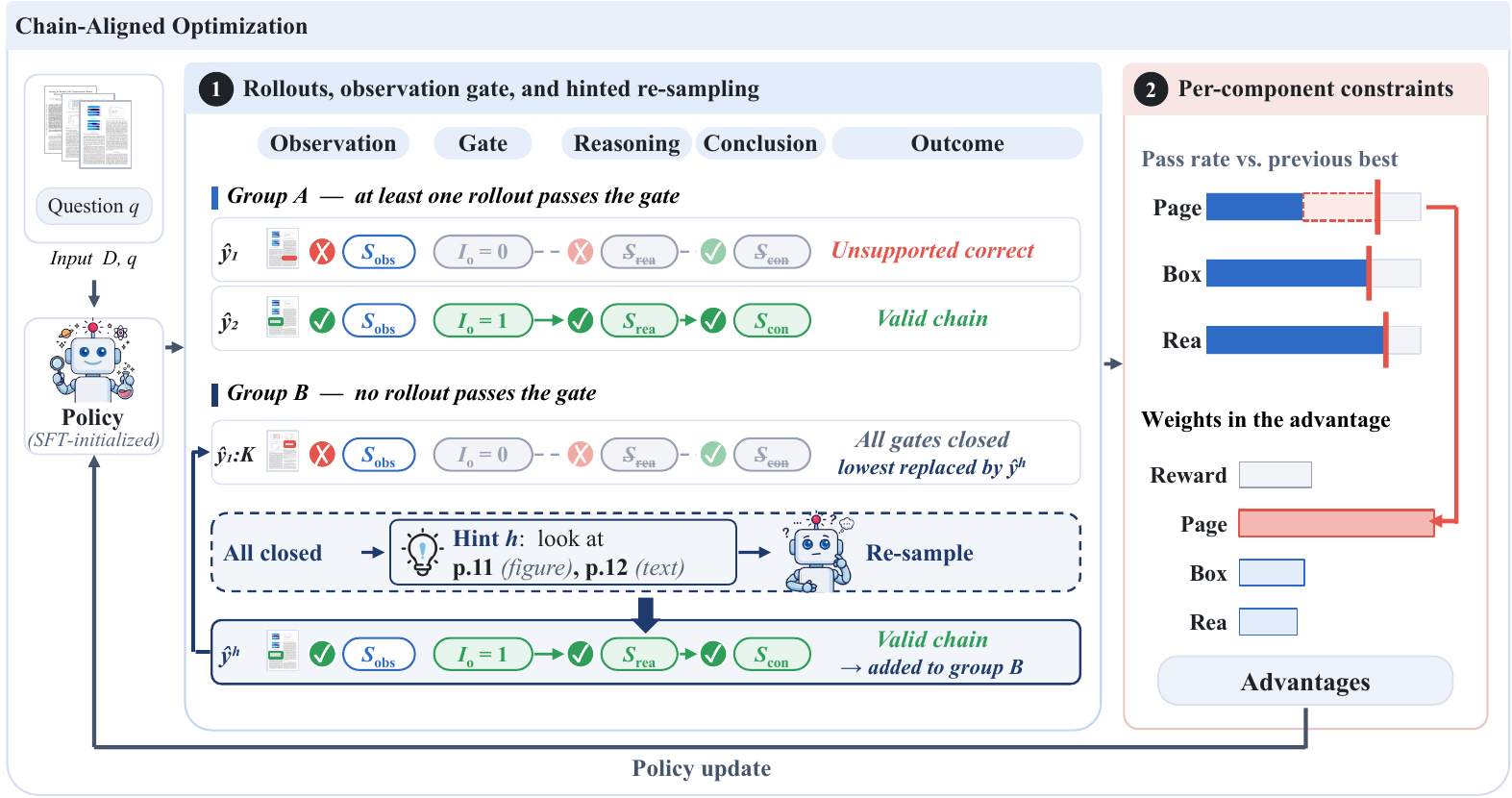}
    \vspace*{-0.5cm}
    \caption {Overview of SciGround. (1) Rollouts are evaluated using an observation-gated reward that credits reasoning and conclusion only when evidence grounding is correct. When all fail the gate, hinted rollout injection re-samples a rollout that passes it, restoring the learning signal. (2) Per-component constraints reweight component scores in the advantage based on previous best pass rates to prevent regression.}
    \label{fig:fig2}
    \vspace*{-0.1cm}
\end{figure}

\myalg{} trains a VLM so that credit flows along the scientific inference chain and an answer earns reward only when it rests on verified evidence, as in Figure~\ref{fig:fig2}. This requires supervision under which each component of a response is verified separately and a learning scheme that follows the order of the chain yet stays learnable when no response reaches a correct observation.

\smallskip\smallskip\noindent
\textbf{Formulation.}
Formally, a paper is a sequence of $N$ page images, $D=(I_1, \dots, I_N)$, and given a question $q$ the policy $\pi_\theta$ responds with a scientific inference chain:
\begin{equation}
\hat{y}=\big(\,\underbrace{\hat{o}}_{\text{observation}},\ \underbrace{\hat{r}}_{\text{reasoning}},\ \underbrace{\hat{c}}_{\text{conclusion}}\,\big)\sim\pi_\theta(\cdot\mid D,q).
\label{eq:chain}
\vspace*{-0.1cm}
\end{equation}
The observation $\hat{o}=\{(\hat{p}_j,\hat{b}_j)\}_{j=1}^{n}$ is the set of regions cited as evidence, each given by a page index $\hat{p}_j\in\{1,\dots,N\}$ and a bbox $\hat{b}_j$ in normalized page coordinates.
The reasoning $\hat{r}$ is free-form text about what these regions show, and the conclusion $\hat{c}$ is the final answer.
Each question comes with a reference chain $y^{*}=(o^{*},r^{*},c^{*})$, consisting of the reference regions $o^{*}=\{(p^{*}_k,b^{*}_k)\}_{k=1}^{m}$, the reference reasoning $r^{*}$, and the reference answer $c^{*}$, and with a rubric R that restates $r^{*}$ as atomic, individually checkable items.

\smallskip\smallskip\noindent
\textbf{Objective.}
We call an inference chain \emph{valid} when its three components are correct and linked. We check each component with binary verifiers~\footnote{The observation passes when every reference region is matched by a cited region on the same page with an intersection-over-union (IoU) of at least $0.5$. The reasoning and the conclusion pass when an LLM judge rates them at least $4$ on a $0$-to-$5$ scale, against the rubric ${R}$ and the reference answer $c^{*}$, respectively. Details are given in Sec.~\ref{sec:exp}.} $\mathbb{I}_o(\hat{o})$, $\mathbb{I}_r(\hat{r})$, and $\mathbb{I}_c(\hat{c})$, which compare the observation with $o^{*}$, the reasoning with the rubric ${R}$, whose items also encode the links, and the conclusion with $c^{*}$. Our objective is to maximize chain accuracy, the probability that a response forms a valid chain:
\begin{equation}
\!\!\mathrm{Acc}_{\mathrm{chain}}(\theta)=\mathbb{E}_{(D,q)}\,\mathbb{E}_{\hat{y}\sim\pi_\theta(\cdot\mid D,q)}\big[\,\mathbb{I}_o(\hat{o})\,\mathbb{I}_r(\hat{r})\,\mathbb{I}_c(\hat{c})\,\big].\!\!
\label{eq:objective}
\end{equation}
To this end, we make the chain \emph{(i) verifiable}, so that each component of an arbitrary response can be checked on its own, \emph{(ii) learnable}, so that a response with a correct observation is available even when the policy samples none, and \emph{(iii) credited in its order}, so that reasoning and conclusion earn reward only when they rest on a correct observation.

\subsection{Verifiable Chain Supervision}
\label{sec:data}

Rewarding a chain in its order presupposes that each component of a sampled response can be judged on its own, automatically and against the paper.
The reference regions $o^{*}$, the rubric ${R}$, and the reference answer $c^{*}$ make this possible and at once provide the SFT label, the RL reward (or advantage), and the test-time metric.

\subsubsection{Verifying each Component}
\label{sec:verification}

The verifiers of Eq. \eqref{eq:objective} decide whether a component passes, which is all that chain accuracy needs as a metric. As a reward, however, a pass or fail decision would treat all failing responses alike and give RL no signal before one succeeds. We therefore pair each decision with a graded score in $[0,1]$ that measures how close the component comes.

\smallskip\smallskip\noindent
\textbf{Observation.} The observation passes, $\mathbb{I}_o(\hat{o})=1$, when every reference region is covered by a cited region on the same page with an IoU of at least $0.5$, the usual criterion for evidence regions~\citep{liu2026look,ma2026citevqa}.
At the page level, with $\hat{P}=\{\hat{p}_j\}_{j=1}^{n}$ and $P^{*}=\{p^{*}_k\}_{k=1}^{m}$ the sets of cited and reference pages, the score is their F1-score~\citep{xiong2026docr1}:
\begin{equation}
S_{\mathrm{page}}(\hat{o},o^{*})={2\,|\hat{P}\cap P^{*}|}/{\big( |\hat{P}|+|P^{*}| \big)}.
\label{eq:page}
\end{equation}
At the \emph{region} level, a hard threshold at $0.5$ would score a near miss with an IoU of $0.45$ no better than a box with an IoU of $0.05$, and the raw IoU would keep rewarding tighter boxes beyond what the criterion requires. We therefore use a smooth threshold $\phi(z)=1/(1+e^{-(z-0.5)/0.1})$, match cited and reference boxes on the same page one-to-one so as to maximize the total $\phi$, and define:
\begin{equation}
S_{\mathrm{box}}(\hat{o},o^{*})=\frac{1}{\max(m,n)}\sum_{k=1}^{m}\phi\big(\mathrm{IoU}(\hat{b}_{(k)},b^{*}_k)\big),
\label{eq:box}
\end{equation}
where $m$ and $n$ are the numbers of reference and cited regions, $\hat{b}_{(k)}$ is the cited box matched to $b^{*}_k$ (IoU zero if unmatched), and the division by $\max(m,n)$ penalizes missed regions and superfluous citations as well~\citep{kancheti2026faithful}.

\smallskip\smallskip\noindent
\textbf{Reasoning.} Two responses can be equally sound without sharing a sentence, so similarity to $r^{*}$ is a poor test of $\hat{r}$. We instead check it against the rubric $R$, following the item-by-item grading of open-ended scientific problems~\citep{wang2026frontierscience} and rubric-based rewards~\citep{gunjal2026rubrics}. The rubric is specific to the question, and each item $u\in R$ is an atomic statement from $r^{*}$, either a reading from a reference region or an inference leading from these readings to $c^{*}$. For evaluation, the reasoning passes, $\mathbb{I}_r(\hat{r})=1$, when an LLM judge rates it at least $4$ on a $0$-to-$5$ scale against $R$. For the reward, the judge marks each item as fully, partially, or not satisfied, $s(u)\in\{1,0.5,0\}$, and the graded score is the mean mark:
\begin{equation}
S_{rea}(\hat{r},R)=({1}/{|R|})\sum_{u\in R}s(u),
\label{eq:reason}
\end{equation}
which credits every correct step while a single rating would only pass or fail the whole reasoning.

\smallskip\smallskip\noindent
\textbf{Conclusion.}
Answers are free-form, often a quantity or a short phrase, so string matching is unreliable. For evaluation, the conclusion passes, $\mathbb{I}_c(\hat{c})=1$, when the judge rates $\hat{c}$ at least $4$ on the same scale given $q$ and $c^{*}$. For the reward, the graded score is the probability of \texttt{Yes} when the judge is asked for a one-word verdict:
\begin{equation}
S_{\mathrm{con}}(\hat{c},c^{*})=P_{\mathrm{judge}}(\texttt{Yes}\mid q,c^{*},\hat{c}),
\label{eq:conclusion}
\end{equation}
separating answers that a pass or fail label would treat alike.

\subsubsection{Constructing the Supervision}
\label{sec:construction}

\textbf{Sourcing.} We collect $2{,}343$ arXiv papers across eight subject categories---including computer science, physics, biology---to span the layouts, notation, and figure conventions of different fields, and parse each page with MinerU~\citep{wang2024mineru}, which returns the bbox and modality type (text, table, figure, or equation) of every layout element, our candidate evidence regions.

\smallskip\noindent
\textbf{Evidence-first Generation.~} Each example is generated from its evidence rather than from the whole paper, which keeps the answer determined by the selected regions and every reasoning step attributable to one of them~\citep{chen2026scimdr}. We first select the $m$ reference regions $o^{*}$ among the parsed regions, with $m=1$ for a single-region question and $m\in\{2,3\}$ for a multi-region question, whose regions must be connected by an explicit cross-reference or a shared entity.

Only the selected ground-truth regions are provided to Gemma-4-31B-it, ensuring that the generated content is grounded in the intended evidence. The model generates a question, reference reasoning $r^{*}$ that explicitly cites each region, and conclusion $c^{*}$. It then decomposes $r^{*}$ into a set of atomic, verifiable rubric items ${R}$.

\smallskip\noindent
\textbf{Quality Control and Data Split.~} Extending the answerability and evidence-ablation checks of~\citep{ma2026citevqa}, four counterfactual tests establish that $o^{*}$ is exactly the evidence required to answer the question.
\begin{itemize}[leftmargin=*,nosep]
\item \emph{No Prior Knowledge.} $q$ is unanswerable without the paper, so prior knowledge cannot replace the observation.
\item \emph{Sufficiency.} It is answerable from $o^{*}$ alone, so the reference chain is itself valid.
\item \emph{Necessity.} It becomes unanswerable when any region of $o^{*}$ is withheld, which justifies requiring all regions in $\mathbb{I}_o$.
\item \emph{Uniqueness.} It is unanswerable from the paper with $o^{*}$ masked, so a response citing other regions is wrong.
\end{itemize}
An example is kept only if two solver models, Gemini 3.1 Flash-Lite and GPT-5.6 Luna, pass all four tests, so that overlap with $o^{*}$ soundly verifies the observation, and if its rubric items are atomic, clear, and supported by their regions. Of $16{,}531$ candidates, $7{,}628$ survive. To balance the eight fields, we subsample the larger ones toward the size of the smallest, which keeps $6{,}506$ examples. We then split these by publication date into a held-out
test set of $1{,}506$ examples from the most recent papers, published from March 2026 onward, and a training set of the remaining $5{,}000$.
The test papers postdate the knowledge cutoff of most compared models, and the test examples are additionally verified by human annotators.
Additional dataset details are provided in the supplementary material (Sec.~A).

\subsection{Chain-Aligned Optimization}
\label{sec:learning}

As base VLMs rarely localize evidence regions at all, \myalg{} first applies SFT on the reference chains, which also fixes the output format on which RL depends, and then GRPO from the resulting policy, with the objectives:

\begin{align}
\mathcal{L}_{\mathrm{SFT}}(\theta)&=-\,\mathbb{E}_{(D,q)}\big[\log\pi_\theta(y^{*}\mid D,q)\big],\label{eq:sft}\\
\mathcal{J}_{\mathrm{GRPO}}(\theta)&=\mathbb{E}_{(D,q)}\Big[\tfrac{1}{K}\textstyle\sum_{\hat{y}_i\in\mathcal{Y}}\ell^{\mathrm{clip}}_{\theta}\big(\hat{y}_i,A_i\big)\Big],\label{eq:grpo}
\end{align}
where $\mathcal{Y}=\{\hat{y}_i\}_{i=1}^{K}\sim\pi_\theta(\cdot\mid D,q)$ is a group of $K$ rollouts, $\ell^{\mathrm{clip}}_{\theta}$ is the clipped surrogate of GRPO, and $A_i$ is the advantage of $\hat{y}_i$, which in standard GRPO is $\widetilde{R}_i$, its reward $R_i=R(\hat{y}_i)$ normalized within the group. \myalg{} keeps both objectives and changes only their inputs: the label $y^{*}$, the group $\mathcal{Y}$, the reward $R$, and the advantage $A_i$.

\smallskip
\subsubsection{Hinted Rollout Injection}
\label{sec:hint}

After SFT, GRPO optimizes a reward that credits reasoning and conclusion only under a correct observation. When no rollout in a group passes $\mathbb{I}_o$, these terms vanish from the advantages, leaving little learning signal for downstream stages and often stalling optimization~\citep{he2026advantage,nie2026gradient}. We therefore inject one rollout with a correct observation, generated by the policy itself under a \emph{hint} $h$ that tells it only where to look. Unlike external rollouts~\citep{yan2025luffy,huang2025boosting}, which pull the update toward imitation~\citep{chu2025sft}, the injected rollout remains close to the policy's own output distribution.

Concretely, the hint gives only the page index $p^{*}_k$ and the modality type (text, table, figure, or equation) of each reference region, and withholds the bbox coordinates, the rubric, and the answer, so the policy must still localize the regions and independently derive the reasoning and conclusion. We sample $\hat{y}^{h}\sim\pi_\theta(\cdot\mid D,q,h)$, accept it if it passes $\mathbb{I}_o$, and let it replace the original lowest-reward rollout $\hat{y}^{-}$, giving $\mathcal{Y}^{+}=(\mathcal{Y}\setminus\{\hat{y}^{-}\})\cup\{\hat{y}^{h}\}$.
The hint is used only to generate $\hat{y}^{h}$. In the update, its likelihood is computed without the hint, as $\pi_\theta(\hat{y}^{h}\mid D,q)$, so the policy learns to produce this response from the input it sees at test time. As $\hat{y}^{h}$ is not sampled from $\pi_\theta(\cdot\mid D,q)$, its contribution to the update is weighted as an off-policy sample~\citep{yan2025luffy}.

\subsubsection{Observation-Gated Reward}
\label{sec:reward}

One piece is still missing. A plain sum of the graded scores of Sec.~\ref{sec:verification} would still reward reasoning and conclusions that rest on the wrong regions. We therefore gate them on the observation decision $\mathbb{I}_o$, so that the reward follows the order of the scientific inference chain:
\begin{align}
R(\hat{y})={}&\underbrace{S_{\mathrm{page}}(\hat{o},o^{*})+S_{\mathrm{box}}(\hat{o},o^{*})}_{\text{observation}}\notag\\
&+\mathbb{I}_o(\hat{o})\,\big[\,\underbrace{S_{\mathrm{rea}}(\hat{r},R)}_{\text{reasoning}}+\underbrace{S_{\mathrm{con}}(\hat{c},c^{*})}_{\text{conclusion}}\,\big]\notag\\
&+\alpha\,\mathbb{I}_o(\hat{o})\,\big[\,\underbrace{S_{o\to r}(\hat{o},\hat{r})+S_{r\to c}(\hat{r},\hat{c})}_{\text{links}}\,\big].
\label{eq:reward}
\end{align}
The observation terms are always rewarded, whereas reasoning and conclusion receive credit only behind the gate. Since links can be aligned only once each component is correct, we run GRPO in two stages, first with the component terms alone ($\alpha=0$) and then, from the resulting policy, with two link terms added ($\alpha=1$).
The first link term asks whether the reasoning actually reads what the response cites. Each cited region is matched to a reference region and earns the highest mark $s(u)$ of Eq.~\eqref{eq:reason} among the rubric items $R_{j}$ that read from it, or zero if it matches none. Averaging over regions gives $S_{o\to r}=({1}/{\max(m,n)})\sum_{j=1}^{n}\max_{u\in R_{j}}s(u)$. The second, $S_{r\to c}\in\{0,1\}$, indicates whether the judge finds that $\hat{c}$ follows from $\hat{r}$, irrespective of its correctness. We defer the details to the supplementary material (Sec. B).

\subsubsection{Per-Component Constraints}
\label{sec:constraints}

The gate orders credit within a rollout, but it cannot keep a component from regressing across updates, and the constraints supply this missing guarantee. The reward is still a single scalar, so the policy can raise it by trading one component for another, for instance by improving the conclusion while its boxes degrade, and a degraded observation in turn silences every term behind the gate. We therefore add per-component constraints~\citep{kancheti2026faithful}, which act not on the reward but on the advantage, replacing $A_i=\widetilde{R}_i$ with $A_i=\widetilde{R}_i+\sum_{s}\lambda_s\,\widetilde{S}_{s,i}$ for $s\in\{\mathrm{page},\mathrm{box},\mathrm{rea}\}$, where $\widetilde{R}_i$ is the group-normalized reward of Eq.~\eqref{eq:reward}, $\widetilde{S}_{s,i}$ is the score $S_s$ of $\hat{y}_i$ normalized in the same way, and each multiplier $\lambda_s\geq 0$ rises while the pass rate of its component is below the highest rate reached so far and falls otherwise. Unlike the fixed thresholds of~\citep{kancheti2026faithful}, this target only moves upward, so the constraints guard against regression rather than enforce a preset bar. Further details on component verification, hinted rollout injection, and constraint updates are provided in the supplementary material (Sec.~B).

\section{Experiments}
\label{sec:exp}

\definecolor{oursbg}{RGB}{232,241,253}

\begin{table}[t]
    \centering
    \caption{Comparison of proprietary, open-source, and fine-tuned models on our in-domain test set (Ours) and two out-of-domain benchmarks (SciEGQA and CiteVQA). Cumulative metrics along the chain: BBox requires a correct observation, Reason.\ requires correct reasoning, and Acc$_\text{chain}$ requires a correct conclusion. The \textbf{best} and \underline{second-best} results are highlighted in bold and underlined, respectively.}
    \vspace*{-0.2cm}
    \label{tab:tab1}
    \footnotesize
    \setlength{\tabcolsep}{5pt}
    \renewcommand{\arraystretch}{1.05}
    \newcommand{\accchain}{\textbf{Acc$_\text{chain}$}}
    \begin{adjustbox}{max width=\textwidth}
    \begin{tabular}{@{} c| l| ccc c ccc ccc @{}}
        \toprule
        \multirow{3}{*}[-1.2ex]{\textbf{Type}} & \multirow{3}{*}[-1.2ex]{\textbf{Model}} & \multicolumn{3}{c}{\textbf{In-Domain}} & & \multicolumn{6}{c}{\textbf{Out-of-Domain}} \\
        \cmidrule(lr){3-5} \cmidrule(lr){7-12}
        & & \multicolumn{3}{c}{\textbf{Ours}} & & \multicolumn{3}{c}{\textbf{SciEGQA}} & \multicolumn{3}{c}{\textbf{CiteVQA}} \\
        \cmidrule(lr){3-5} \cmidrule(lr){7-9} \cmidrule(lr){10-12}
        & & \textbf{BBox} & \textbf{Reason.} & \accchain & & \textbf{BBox} & \textbf{Reason.} & \accchain & \textbf{BBox} & \textbf{Reason.} & \accchain \\
        \midrule

        \multirow{3}{*}{\rotatebox[origin=c]{90}{\textbf{Prop.}}}
        & Gemini 3.8 Flash  & 41.17 & 39.84 & 39.31 & & 22.12 & 20.77 & 20.54 & 42.59 & 41.01 & 39.12 \\
        & GPT-6.1 Terra         & 62.08 & \underline{58.10} & \underline{56.44} & & 28.56 & 26.41 & 25.62 & \underline{54.26} & \textbf{47.95} & \textbf{44.16} \\
        & GPT-6 Luna               & 15.60 & 12.48 & 11.82 & & 8.69  & 6.66  & 5.98  & 12.93 & 7.89  & 7.26  \\
        \cmidrule{1-12}

        \multirow{3}{*}{\rotatebox[origin=c]{90}{\textbf{Open.}}}
        & GLM-4.6V              & 12.55 & 8.17  & 7.70  & & 10.84 & 6.32  & 5.64  & 11.36 & 7.89  & 6.94  \\
        & Qwen3.8 Flash        & 8.50  & 6.77  & 6.57  & & 10.50 & 8.35  & 8.01  & 9.78  & 7.26  & 6.31  \\
        & DeepSeek-V4.1-Flash & 9.36  & 7.77  & 7.64  & & 10.84 & 7.90  & 7.45  & 6.94  & 5.05  & 4.73  \\
        \cmidrule{1-12}

        & InternVL3.5-8B  & 0.07  & 0.00  & 0.00  & & 0.11  & 0.11  & 0.11  & 0.00  & 0.00  & 0.00  \\
        \rowcolor{oursbg}
        \cellcolor{white} & \quad + \textbf{SciGround (ours)} & \underline{69.72} & 45.75 & 41.30 & & 31.49 & 18.96 & 17.83 & 44.48 & 26.81 & 23.66 \\
        \cmidrule{2-12}
        & Qwen3.5-4B             & 2.72  & 1.86  & 1.73  & & 0.79  & 0.56  & 0.45  & 4.73  & 2.84  & 2.84  \\
        \rowcolor{oursbg}
        \cellcolor{white} & \quad + \textbf{SciGround (ours)} & 68.39 & 57.44 & 54.38 & & \underline{32.28} & 23.93 & 22.46 & 41.64 & 30.91 & 27.76 \\
        \cmidrule{2-12}
        & Qwen3.5-9B            & 2.06  & 1.53  & 1.39  & & 2.03  & 1.24  & 1.02  & 3.47  & 2.52  & 2.52  \\
        \rowcolor{oursbg}
        \cellcolor{white}\multirow{-7}{*}{\rotatebox[origin=c]{90}{\textbf{Fine-tuned}}}
        & \quad + \textbf{SciGround (ours)}               & \textbf{82.87} & \textbf{74.30} & \textbf{71.38} & & \textbf{40.29} & \textbf{30.70} & \textbf{29.68} & \textbf{56.15} & \underline{46.37} & \underline{41.32} \\
        \bottomrule
    \end{tabular}
    \end{adjustbox}
\end{table}

\textbf{Dataset.} We evaluate on three document VQA benchmarks: our in-domain test set and two out-of-domain benchmarks, SciEGQA~\citep{yu2025sciegqa} and CiteVQA~\citep{ma2026citevqa}. Our test set comprises 748 documents and 1,506 QA pairs spanning eight fields, with no paper overlap with the training data. Its QA pairs and reasoning rubrics are generated through our pipeline, followed by filtering and human verification. SciEGQA and CiteVQA also cover scientific documents, and none of their papers overlap with ours. We exclude documents longer than 20 pages, yielding 48 documents and 886 QA pairs for SciEGQA and 154 documents and 317 QA pairs for CiteVQA. Since both lack reasoning rubrics, we generate and verify them with the same pipeline. We keep their original evidence regions and add only the rubrics. All documents are rendered as page images.

\smallskip\smallskip
\noindent\textbf{Evaluation.} We report answer accuracy (Acc$_\text{ans}$) and chain accuracy (Acc$_\text{chain}$). Acc$_\text{ans}$ measures answer correctness, while Acc$_\text{chain}$ additionally requires correct observation and reasoning, following the criteria in Sec.~\ref{sec:method}. We use Claude Haiku 5.5 to evaluate reasoning against the rubric and conclusions against references. All models receive identical page images and prompts and use greedy decoding. Further details on the evaluation protocol and judge validation are provided in the supplementary material (Sec.~C).

\smallskip\smallskip
\noindent\textbf{Baselines and Implementation.} We compare against three proprietary VLMs (Gemini 3.8 Flash, GPT-6.1 Terra, and GPT-6 Luna) and three open-source VLMs (GLM-4.6V, Qwen3.8 Flash, and DeepSeek-V4.1-Flash). We further evaluate training effectiveness across InternVL3.5-8B and Qwen3.5-4B/9B, and compare our RL method with FGRPO~\citep{kancheti2026faithful}, LAT~\citep{liu2026look}, DocSeeker~\citep{yan2026docseeker}, and H-GRPO~\citep{peh2026h} under identical training settings.

We adopt three backbone models and apply LoRA~\citep{hu2022lora} (rank $32$, scaling factor $64$) to all linear layers of the language model, while freezing the vision encoder and projector. During image preprocessing, we set \texttt{max\_num=6} for InternVL and resize Qwen input images to a maximum dimension of $1{,}024$ pixels. For SFT, we train on the $5{,}000$ training examples for $2$ epochs with a batch size of $12$ and a learning rate of $1 \times 10^{-4}$. We then run GRPO twice on the same examples, split into disjoint subsets of $2{,}027$ and $2{,}973$, for $272$ and $398$ steps, respectively, using a learning rate of $2 \times 10^{-5}$ and a group of $8$ rollouts sampled at temperature $1.0$ with at most $2{,}048$ tokens. Qwen3.8-27B serves as the reward judge for reasoning and conclusion correctness. Additional details on model configurations and implementation are provided in the supplementary material (Sec.~D).

\subsection{Main Results}

To assess the generalization of \myalg{} and isolate the contributions of training data and RL optimization, we conduct three complementary comparisons. First, Table~\ref{tab:tab1} compares proprietary and open-source VLMs with three backbones evaluated before and after applying \myalg{} across three scientific DocVQA benchmarks. Second, Table~\ref{tab:tab2} examines the effectiveness of our SFT data against existing training data under different dataset sizes. Finally, Table~\ref{tab:tab3} compares \myalg{} with four GRPO-based methods under identical training settings to assess the effectiveness of our chain-aligned optimization.

\smallskip\smallskip
\begin{wraptable}{r}{0.5\textwidth}
    \centering
    \vspace*{-0.5cm}
    \caption{Chain accuracy of Qwen3.5-9B fine-tuned with SFT on different training data. $^\dagger$In-domain benchmark for each training set; CiteVQA is out-of-domain for all.}
    \label{tab:tab2}
    \vspace*{-0.2cm}
    \footnotesize
    \setlength{\tabcolsep}{5pt}
    \renewcommand{\arraystretch}{1.1}
    \begin{adjustbox}{max width=\linewidth}
    \begin{tabular}{l |c ccc |c}
        \toprule
        \textbf{Training data} & \textbf{\#} & \textbf{Ours} & \textbf{SciEGQA} & \textbf{CiteVQA} & \textbf{Avg.} \\
        \midrule
        SciEGQA  & 5K & 16.73 & 20.54$^\dagger$ & 9.46 & 15.58 \\
        SciEGQA (full) & 19K  & 9.89 & 8.80$^\dagger$ & 4.73 & 7.81 \\
        \midrule
        \rowcolor{oursbg}
        \textbf{Ours}  & 5K  & \textbf{65.34}$^\dagger$ & \textbf{27.88} & \textbf{36.91} & \textbf{43.38} \\
        \bottomrule
    \end{tabular}
    \end{adjustbox}
    \vspace*{0.2cm}
\end{wraptable}

\noindent\textbf{Performance and Generalization.} As shown in Table~\ref{tab:tab1}, even strong proprietary VLMs exhibit limited chain accuracy, while open-source models struggle to produce valid inference chains. In contrast, \myalg{} consistently improves bbox grounding, reasoning, and chain accuracy across all three backbones (InternVL3.5-8B and Qwen3.5-4B/9B). Notably, Qwen3.5-9B with \myalg{} achieves the highest chain accuracy on our held-out test set and SciEGQA, surpassing all proprietary models, while remaining competitive on CiteVQA. These improvements extend to out-of-domain benchmarks with different evidence annotation conventions. Despite these differences, \myalg{} consistently improves BBox accuracy, including on SciEGQA, whose evidence regions are human-annotated rather than parsed by MinerU~\citep{wang2024mineru}, suggesting that the gains reflect transferable evidence localization rather than adaptation to a specific annotation convention.

\smallskip\smallskip
\begin{table}[t]
\centering
\begin{minipage}[t]{0.52\textwidth}
    \centering
    \caption{Comparison of GRPO-based methods on Qwen3.5-9B, averaged over three benchmarks. All methods use the same SFT checkpoint and training settings, differing only in their objectives. $\Delta$Acc$_\text{chain}$ denotes improvement over SFT.}
    \label{tab:tab3}
    \vspace*{-0.2cm}
    \scriptsize
    \setlength{\tabcolsep}{4pt}
    \renewcommand{\arraystretch}{1.42}
    \begin{adjustbox}{max width=\linewidth}
    \begin{tabular}{l|cc|c}
        \toprule
        \textbf{Method} & \textbf{Acc$_\text{ans}$} & \textbf{Acc$_\text{chain}$} & \textbf{$\Delta$Acc$_\text{chain}$} \\
        \midrule
        SciGround (SFT)                 & 68.17 & 43.38 & -- \\
        \midrule
        + FGRPO~\citep{kancheti2026faithful} & 68.08 & 43.70 & +0.32 \\
        + LAT~\citep{liu2026look}            & 69.77 & 45.76 & +2.38 \\
        + DocSeeker~\citep{yan2026docseeker}   & 70.72 & 46.38 & +3.00 \\
        + H-GRPO~\citep{peh2026h}             & 67.71 & 43.68 & +0.30 \\
        \midrule
        \rowcolor{oursbg}
        \textbf{SciGround (Ours)}         & \textbf{71.07} & \textbf{47.46} & \textbf{+4.08} \\
        \bottomrule
    \end{tabular}
    \end{adjustbox}
\end{minipage}\hfill
\begin{minipage}[t]{0.455\textwidth}
    \centering
    \caption{Ablation study of reward formulations and training strategies on Qwen3.5-9B, evaluated on our held-out test set.}
    \vspace{-0.2cm}
    \label{tab:tab4}
    \scriptsize
    \setlength{\tabcolsep}{6pt}
    \renewcommand{\arraystretch}{1.15}

    \begin{adjustbox}{max width=\linewidth}
    \begin{tabular}{@{}lcccc@{}}
        \toprule
        \multirow{2}{*}[-0.5ex]{\textbf{Setting}} &
        \multirow{2}{*}[-0.5ex]{\textbf{Acc$_\text{ans}$}} &
        \multicolumn{3}{c}{\textbf{Inference Chain}} \\
        \cmidrule(lr){3-5} & & \textbf{BBox} & \textbf{Reason.} & \textbf{Acc$_\text{chain}$} \\
        \midrule
        SFT-only & 77.56 & 81.41 & 68.66 & 65.34 \\
        \midrule
        \rowcolor{gray!15}
        \multicolumn{5}{@{}l}{\textit{Reward formulation}} \\
        \quad Vanilla GRPO & 81.08 & 81.81 & 72.38 & 69.39 \\
        \quad Additive      & 82.01 & 82.34 & 72.91 & 70.39 \\
        \quad Single-run    & 78.88 & \textbf{83.53} & 73.77 & 69.19 \\
        \midrule
        \rowcolor{gray!15}
        \multicolumn{5}{@{}l}{\textit{Training strategy}} \\
        \quad w/o Constraints  & 80.81 & 83.00 & 73.04 & 69.79 \\
        \quad w/o Hint Injection & 78.95 & 82.60 & 72.91 & 68.59 \\
        \midrule
        \textbf{SciGround (Ours)} & \textbf{82.34} & 82.87 & \textbf{74.30} & \textbf{71.38} \\
        \bottomrule
    \end{tabular}
    \end{adjustbox}
\end{minipage}
\vspace{-0.2cm}
\end{table}

\noindent\textbf{Effect of Training Data.} Table~\ref{tab:tab2} compares our SFT data with the SciEGQA training data. With only 5K samples, our data achieves the highest average chain accuracy of 43.38\%, above both the size-matched SciEGQA subset (15.58\%) and its full 19K training set of papers within 20 pages (7.81\%). Supervision with evidence boxes and answers leaves the reasoning between them unsupervised, so a model can learn where to look and what to answer without learning how to derive one from the other. Indeed, scaling such data from 5K to 19K lowers chain accuracy further, and the drop comes mainly from reasoning. Reasoning thus has to be supervised directly, which is what the rubric in our verifiable chain supervision provides.

\smallskip\smallskip
\noindent\textbf{Comparison with RL Methods.}
Table \ref{tab:tab3} compares \myalg{} with four GRPO-based methods that also reward visual grounding or reasoning, under the same SFT checkpoint, training data, and rollout budgets. While existing methods improve chain accuracy to varying degrees, DocSeeker~\citep{yan2026docseeker} achieves the strongest baseline gain of 3.00 percentage points over SFT. In contrast, \myalg{} achieves the highest chain accuracy of 47.46\%, improving upon SFT by 4.08 percentage points, while also attaining the highest answer accuracy of 71.07\%. These results highlight the effectiveness of combining observation-gated rewards with hinted rollout injection to reinforce valid inference chains while maintaining answer correctness.

\subsection{Ablation Study}

\begin{wrapfigure}{r}{0.42\textwidth}
  \centering
  \vspace{-0.4cm}
  \includegraphics[width=\linewidth]{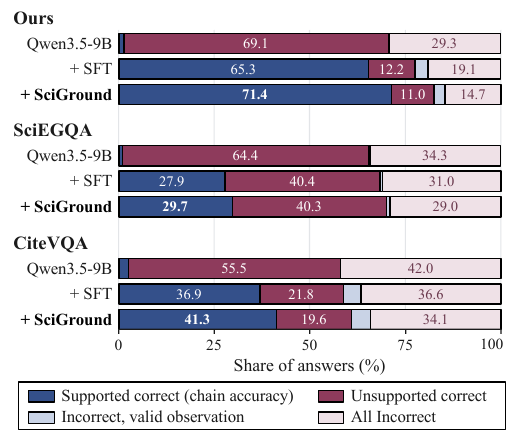}
  \vspace*{-0.6cm}
  \caption{Breakdown of answer correctness and inference chain validity on Ours, SciEGQA, and CiteVQA using Qwen3.5-9B.}
  \label{fig:fig3}
  \vspace{-0.3cm}
\end{wrapfigure}
Table~\ref{tab:tab4} evaluates the contributions of our reward formulation and training strategy on the held-out test set using Qwen3.5-9B, reporting Acc$_\text{ans}$ alongside BBox, Reasoning, and Acc$_\text{chain}$. \emph{Vanilla GRPO} rewards only the answer, \emph{Additive} sums the graded scores without a gate, and \emph{Single-run} uses our full reward in one GRPO run. Vanilla GRPO improves Acc$_\text{chain}$ from 65.34\% to 69.39\%, while our full method achieves the highest Acc$_\text{chain}$ of 71.38\% and Acc$_\text{ans}$ of 82.34\%. Notably, although Single-run achieves the highest BBox accuracy, our method maintains comparable grounding performance while achieving higher reasoning accuracy, leading to superior overall chain correctness. Removing per-component constraints reduces Acc$_\text{chain}$ to 69.79\% despite slightly higher BBox accuracy, as reasoning accuracy regresses. Furthermore, removing hinted rollout injection causes the largest drop in Acc$_\text{chain}$ to 68.59\%. Without injection, the gated reward even falls below Vanilla GRPO, because groups in which no rollout passes the gate give no signal for reasoning or conclusion. The gate thus pays off only when combined with injection.

\subsection{Scientific Inference Chain Analysis}
\leavevmode\par\vspace{-\baselineskip}
\begin{wrapfigure}{R}{0.45\textwidth}
  \centering
  \vspace{-0.4cm}
  \includegraphics[width=\linewidth]{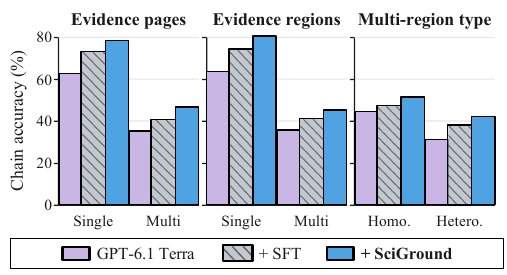}
  \vspace*{-0.6cm}
  \caption{Chain accuracy across different evidence structures on our held-out test set. Questions are categorized by the number of evidence pages, the number of evidence regions, and region type (homogeneous vs. heterogeneous) for multi-region questions.}
  \label{fig:fig4}
  \vspace{-0.3cm}
\end{wrapfigure}
\noindent\textbf{Supported vs. Unsupported Answers.} We categorize responses by chain validity and answer correctness in Figure \ref{fig:fig3}. Correct answers are divided into supported ones (blue), which constitute Acc$_\text{chain}$, and unsupported ones (red), which arise from invalid evidence grounding or reasoning. Notably, nearly all correct answers from the base model are unsupported (96--98\% across benchmarks), highlighting the limitations of answer accuracy alone. Compared with SFT, \myalg{} increases supported correct answers by 6.0, 1.8, and 4.4 percentage points on our held-out test set, SciEGQA, and CiteVQA, respectively. It also reduces unsupported correct answers on our held-out test set and CiteVQA. These results demonstrate that \myalg{} improves chain alignment, enabling more answers to be supported by valid evidence and reasoning.

\smallskip\smallskip

\noindent\textbf{Robustness to Evidence Complexity.} We analyze evidence complexity on our held-out test set along three axes: \emph{page-level complexity} (single- vs. multi-page), \emph{region-level complexity} (single- vs. multi-region), and \emph{region-type diversity} (homogeneous vs. heterogeneous), as shown in Figure~\ref{fig:fig4}. All three models degrade as evidence complexity increases, but \myalg{} remains the most accurate in every setting, outperforming both the strongest proprietary VLM and the SFT baseline on multi-page/region and heterogeneous evidence. This suggests that chain-aligned optimization improves inference chains across evidence structures, although complex evidence remains challenging.

\section{Conclusion}
\label{sec:conclusion}

Strong VLMs often answer questions about scientific papers correctly without evidence or reasoning that supports the answer, which means that answer accuracy overstates their reliability. \myalg{} addresses this challenge by aligning training with the scientific inference chain. Specifically, verifiable chain supervision makes each component checkable, and observation-gated rewards, hinted rollout injection, and per-component constraints reinforce only valid chains. Across three benchmarks, a 9B open-source model trained with \myalg{} reaches clearly higher chain accuracy, which suggests that reliability comes from supervising and rewarding the whole chain, not the answer alone.

\section*{LLM Usage Statement}

The authors used LLMs at several stages of this work and retain full responsibility for all scientific claims, experimental results, and findings. ChatGPT was used to improve manuscript readability, correct grammar, and refine author-written text, including the related work section. In the experimental methodology, Qwen3.8-27B served as an LLM judge to assess sampled responses during training, Claude Haiku 5.5 served as the LLM judge for all reported evaluation results, and Gemma-4-31B-it served as a second judge in the judge-validation experiment in the supplementary material, all following author-defined criteria. In addition, Claude generated and debugged portions of the implementation, which the authors reviewed, tested, and edited. Gemma-4-31B-it generated question--answer pairs, reference reasoning, and reasoning rubrics from evidence regions selected by author-defined rules, with the authors reviewing, filtering, and approving all resulting data. For dataset quality control, Gemini 3.1 Flash-Lite and GPT-5.6 Luna were used as solver models to validate and filter the resulting questions, following author-defined criteria. The authors did not use LLMs to generate research ideas, hypotheses, claims, or conclusions, and performed all experimental design and supervision themselves.

\bibliographystyle{assets/plainnat}
\bibliography{colm2026_conference}
\clearpage
\appendix
\renewcommand{\thetable}{S\arabic{table}}
\renewcommand{\thefigure}{S\arabic{figure}}
\renewcommand{\theequation}{S\arabic{equation}}
\makeatletter
\@ifundefined{theHtable}{}{\renewcommand{\theHtable}{S\arabic{table}}}
\@ifundefined{theHfigure}{}{\renewcommand{\theHfigure}{S\arabic{figure}}}
\@ifundefined{theHequation}{}{\renewcommand{\theHequation}{S\arabic{equation}}}
\makeatother
\setcounter{table}{0}
\setcounter{figure}{0}
\setcounter{equation}{0}

\setcounter{section}{0}
\renewcommand{\thesection}{\Alph{section}}

\section{Details of Dataset}
\label{sec:supp_dataset}

This section provides the details of the datasets used in our experiments. We first describe our training and evaluation dataset. Each sample pairs a scientific paper of up to 20 pages, rendered as PNG images, with a question. It is annotated with evidence regions (page index and normalized bounding box coordinates), a reference reasoning chain, and the final answer. We present its construction pipeline (Sec.~\ref{sec:supp_pipeline}), filtering pipeline (Sec.~\ref{sec:filter_pipeline}), human verification (Sec.~\ref{sec:supp_human}), and statistics (Sec.~\ref{sec:supp_stats}). At the end, we report the exact composition of the existing benchmarks used for out-of-domain evaluation (Sec.~\ref{sec:supp_ood}).

\subsection{Construction Pipeline}
\label{sec:supp_pipeline}

\begin{figure}[t]
    \centering
    \includegraphics[width=\textwidth]{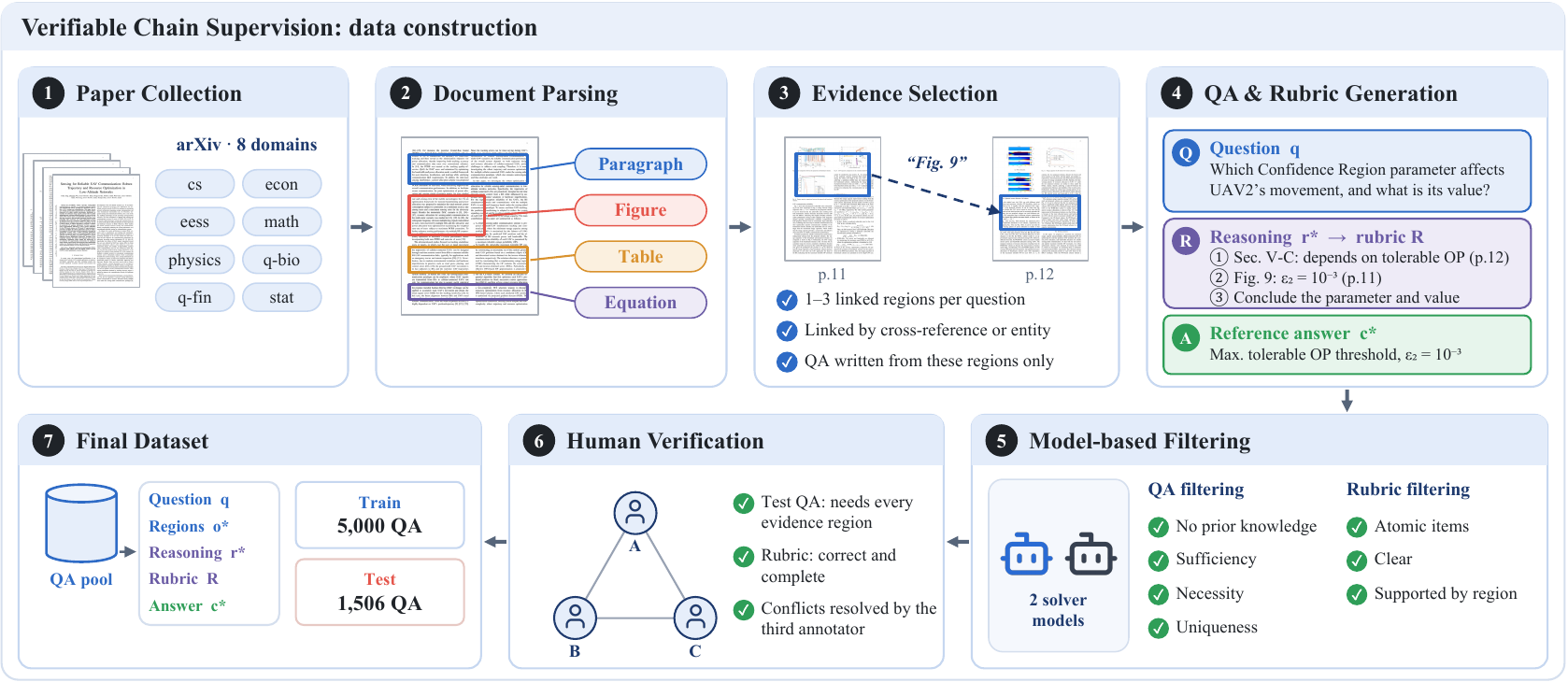}
    \vspace{-0.7cm}
    \caption{Overview of the dataset construction pipeline.}
    \label{fig:figs1}
\end{figure}

Figure~\ref{fig:figs1} gives an overview of the construction pipeline.

\noindent\textbf{Paper Collection.}
We collect papers through the arXiv API from eight top-level categories: Computer Science (cs), Economics (econ), Electrical Engineering and Systems Science (eess), Mathematics (math), Physics (physics), Quantitative Biology (q-bio), Quantitative Finance (q-fin), and Statistics (stat).
We keep only papers of up to 20 pages and render each page as a PNG image at 300 DPI.
The training set is built from 2,343 papers published between November 2023 and June 2026.
The test set is built from 748 papers published between March and October 2026.

\smallskip\smallskip
\noindent\textbf{QA and Rubric Generation.}
We use Gemma-4-31B-it as both the generator and the initial verifier throughout the pipeline.
Each paper is parsed with MinerU into units such as text paragraphs, tables, figures, and equations, each with a page index and a bounding box.
We select one to three related units as evidence, preferring units linked by cross-references or shared entities across different pages.
From the selected evidence, the model generates a question, an answer, and reasoning steps such that the question requires every evidence region.
The model also writes a rubric that checks the facts from each evidence region, the links between them, and the final answer.
Lastly, it writes a gold reasoning that cites each evidence region, and regenerates it until it achieves a full rubric score. The prompts used for QA generation and rubric generation are provided in Figures~\ref{fig:prompt_qagen} and ~\ref{fig:prompt_rubricgen}, respectively.

\subsection{Filtering Pipeline} \label{sec:filter_pipeline}
\noindent\textbf{QA verification.}
The four counterfactual tests of Sec.~3.1 are run with two solver models in sequence, Gemini 3.1 Flash-Lite and then GPT-5.6 Luna, both at temperature $0$ with reasoning disabled. A Qwen3.8-27B judge decides whether each solver answer is correct, and a long-form answer counts as correct only if it states every key point without contradicting the reference. In the necessity test, a region whose removal leaves the question answerable is demoted to optional rather than causing the example to be dropped, provided that it is one part of a multi-region evidence unit. This step keeps $8{,}491$ of the $16{,}531$ candidates.

\smallskip\smallskip
\begin{wraptable}{r}{0.5\textwidth}
\centering
\small
\setlength{\tabcolsep}{4pt}
\vspace*{-0.5cm}
\caption{Human verification of automatic filtering on 300 randomly
sampled test QA pairs. We report human acceptance rates (\%) with 95\% confidence intervals and inter-annotator agreement measured by Gwet's AC1.}
\vspace{-0.3cm}
\label{tab:supp_human}
\begin{adjustbox}{max width=\linewidth}
\begin{tabular}{lccc}
\toprule
Filter & Human accept & Accept. (95\% CI) & AC1 \\
\midrule
Evidence & 297/300 & 99.0 $\pm$ 1.0 & 0.97 \\
Rubric   & 299/300 & 99.7 $\pm$ 0.6 & 0.98 \\
\bottomrule
\end{tabular}
\end{adjustbox}
\end{wraptable}
\noindent\textbf{Rubric verification.}
We use Gemini 3.1 Flash-Lite to verify each rubric item for atomicity, clarity, and consistency with its evidence region, and to assess whether the rubric as a whole covers all information necessary to answer the question. Items that fail are rewritten by GPT-5.6 Luna and checked again, and those that still fail are removed. We discard the examples whose rubric fails the coverage check or becomes empty, which leaves $7{,}628$ examples before the field balancing and data split of Sec.~3.1.

\subsection{Human Verification}
\label{sec:supp_human}

\definecolor{groupgray}{gray}{0.92}

\begin{wraptable}{R}{0.5\textwidth}
    \centering
    \vspace{-0.5cm}
    \small
    \setlength{\tabcolsep}{4.5pt}
    \caption{Statistics of our training and test sets. Evidence-type percentages are computed over evidence regions, while homogeneous and heterogeneous percentages are computed over multi-evidence QA pairs.}
    \label{tab:supp_tab1}
    \vspace{-0.2cm}
    \begin{adjustbox}{max width=\linewidth}
    \begin{tabular}{@{}lrr@{}}
        \toprule
         & \textbf{Train} & \textbf{Test} \\
        \midrule
        \rowcolor{groupgray}
        \multicolumn{3}{@{}l}{\textit{General}} \\
        \# Papers              & 2,343 & 748 \\
        \# QA pairs            & 5,000 & 1,506 \\
        QA per paper (range)   & 2.13 (1--8) & 2.01 (1--7) \\
        Publication period     & 2023.11--2026.06 & 2026.03--2026.10 \\
        \midrule
        \rowcolor{groupgray}
        \multicolumn{3}{@{}l}{\textit{Evidence type}} \\
        Paragraph              & 4,935 (76.4\%) & 1,450 (76.4\%) \\
        Table                  & 671 (10.4\%) & 199 (10.5\%) \\
        Figure                 & 398 (6.2\%) & 98 (5.2\%) \\
        Equation               & 458 (7.1\%) & 152 (8.0\%) \\
        \midrule
        \rowcolor{groupgray}
        \multicolumn{3}{@{}l}{\textit{Domain}} \\
        cs                     & 870 (17.4\%) & 270 (17.9\%) \\
        econ                   & 365 (7.3\%) & 100 (6.6\%) \\
        eess                   & 660 (13.2\%) & 199 (13.2\%) \\
        math                   & 484 (9.7\%) & 149 (9.9\%) \\
        physics                & 823 (16.5\%) & 253 (16.8\%) \\
        q-bio                  & 728 (14.6\%) & 230 (15.3\%) \\
        q-fin                  & 506 (10.1\%) & 146 (9.7\%) \\
        stat                   & 564 (11.3\%) & 159 (10.6\%) \\
        \midrule
        \rowcolor{groupgray}
        \multicolumn{3}{@{}l}{\textit{Evidence structure}} \\
        Single-evidence        & 3,613 (72.3\%) & 1,127 (74.8\%) \\
        Multi-evidence (2 / 3) & 1,312 / 75 & 365 / 14 \\
        \quad Homogeneous      & 435 (31.4\%) & 131 (34.6\%) \\
        \quad Heterogeneous    & 952 (68.6\%) & 248 (65.4\%) \\
         Single-page            & 3,735 (74.7\%) & 1,179 (78.3\%) \\
        Multi-page             & 1,265 (25.3\%) & 327 (21.7\%) \\
        \bottomrule
    \end{tabular}
    \end{adjustbox}
    \vspace*{-0.7cm}
\end{wraptable}

We verify the output of our pipeline with human annotators on the test set. As the training and test sets are produced by the same pipeline and pass the same automatic filters, this verification assesses the pipeline itself and not only the examples that are inspected.

\smallskip\smallskip
\noindent\textbf{Protocol.}
Three graduate students in artificial intelligence review 300 examples drawn at random from the $1{,}506$ test examples. They are compensated above the U.S. federal minimum wage. The sample is divided into three disjoint subsets of 100, and each annotator reviews two of them, so that every example is reviewed independently by two annotators and their disagreements are resolved by the third. For the evidence, the annotators judge whether the reference regions are necessary to answer the question. For the rubric, they judge each item for correctness, redundancy, clarity, and atomicity, and rate the rubric as good, as having minor issues that do not prevent grading, or as unacceptable.

\smallskip\smallskip
\noindent\textbf{Results.}
Table~\ref{tab:supp_human} shows that the annotators accept $99.0\%$ of the evidence annotations and $99.7\%$ of the rubrics, with high agreement between them (Gwet's AC1 of $0.97$ and $0.98$). We report AC1 since almost all labels fall into one class. With the finite population correction for $N = 1{,}506$ and $n = 300$, the acceptance rates on the full test set are estimated at $99.0 \pm 1.0\%$ and $99.7 \pm 0.6\%$ at the $95\%$ confidence level. Under the strictest criterion, $80.7\%$ of the rubrics have no issue at all, $19.0\%$ have only minor issues, and $0.3\%$ are unacceptable. These results indicate that the automatic filters of the pipeline reliably yield examples whose evidence is necessary and whose rubrics are usable for grading, which supports the reliability of both the test set and the training set built by the same pipeline.

\subsection{Dataset Statistics}
\label{sec:supp_stats}
Table~\ref{tab:supp_tab1} summarizes the statistics of our training and test sets.
The two splits have similar distributions across all categories, so the test set reflects the training distribution while covering more recent papers.
The eight domains are roughly balanced, each accounting for 6.6--17.9\% of QA pairs.
Paragraphs make up about 76\% of evidence regions, and about three-quarters of QA pairs rely on a single evidence region.
This skew comes from our filtering, which requires a question to use all of its evidence regions.
Many multi-evidence candidates turn out to be answerable from only one region, and are therefore reduced to fewer regions or removed.
Multi-evidence QA pairs that survive this filtering mostly combine different evidence types (about two-thirds are heterogeneous), and about a quarter of all QA pairs require evidence spread over multiple pages.

\subsection{Out-of-Domain Benchmarks}
\label{sec:supp_ood}

We evaluate out-of-domain generalization on two existing benchmarks for evidence-grounded question answering over scientific documents: SciEGQA~\citep{yu2025sciegqa} and
CiteVQA~\citep{ma2026citevqa}. Since our models take all pages of a document as input, we retain only documents with up to 20 pages, following the same limit as our dataset (\cref{sec:supp_pipeline}). As neither benchmark provides rubrics, we generate and verify rubrics for the retained QA pairs. Table~\ref{tab:supp_ood_filter} reports the number of documents and QA pairs retained at each stage.

\smallskip\smallskip
\begin{wraptable}{r}{0.5\textwidth}
\centering
\small
\setlength{\tabcolsep}{4.5pt}
\vspace*{-0.5cm}
\caption{Filtering of the out-of-domain benchmarks.}
\vspace{-0.3cm}
\label{tab:supp_ood_filter}
\begin{adjustbox}{max width=\linewidth}
\begin{tabular}{@{}lrr@{}}
\toprule
 & \# Docs & \# QA \\
\midrule
\rowcolor{groupgray}
\multicolumn{3}{@{}l}{\textit{SciEGQA}} \\
Original                    & 80  & 1,623 \\
$\leq$ 20 pages             & 48  & 929 \\
After rubric verification   & 48  & \textbf{886} \\
\midrule
\rowcolor{groupgray}
\multicolumn{3}{@{}l}{\textit{CiteVQA}} \\
Original (all)              & 711  & 1,897 \\
\quad Single-document       & 574 & 987 \\
\quad Multi-document, 1-Gold & 242 & 487 \\
\quad Multi-document, N-Gold (excluded) & 295 & 423 \\
$\leq$ 20 pages (gold document) & 164 & 363 \\
After rubric verification   & 154 & \textbf{317} \\
\bottomrule
\end{tabular}
\end{adjustbox}
\end{wraptable}
\noindent\textbf{Benchmark Filtering.}
For SciEGQA, the 20-page limit reduces the number of QA pairs from 1,623 to 929. CiteVQA contains both single-document and multi-document questions. For multi-document questions, we retain only those whose evidence is contained within a single document and use that document as input, consistent with our single-document setting. After filtering, 363 of the original 1,897 QA pairs remain.

\smallskip\smallskip
\noindent\textbf{Rubric Generation and Verification.}
For each retained QA pair, we follow the same rubric generation and verification procedure as for our dataset (\cref{sec:supp_pipeline}). Given the question, reference answer, and gold evidence regions, we generate a rubric and verify its ability to distinguish correct reasoning from flawed reasoning variants. Rubrics that fail verification are regenerated with feedback, and QA pairs whose rubrics still fail are discarded. This process removes 43 pairs from SciEGQA and 46 from CiteVQA, resulting in 886 QA pairs across 48 documents and 317 QA pairs across 154 documents, respectively.

\section{Method Details}
\label{sec:supp_method}

This section details the RL training of \textsc{SciGround}. We describe how each component of a sampled response is scored to form the reward and the pass rates, how hinted rollouts are generated and injected into a group, and how the multipliers of the per-component constraints are updated.

\subsection{Component Verification}
\label{sec:supp_scores}

\noindent\textbf{Response format check.}
Box coordinates are normalized to $[0, 1000]$ on both axes. A response fails the format check if (1)~it cannot be parsed, has an empty conclusion, or cites no region, (2)~it cites over 12 regions, (3)~a coordinate falls outside $[-1, 1001]$, (4)~a cited box covers less than $0.1\%$ or more than $60\%$ of its page, or (5)~it cites identical boxes on the same page. Such a response receives $I_o = 0$ and zero for every score, and counts as a failure in the pass rates.

\smallskip\smallskip
\noindent\textbf{Observation.} For $S_{\text{box}}$ (Eq.~(4)), cited and reference boxes on the same page are matched one-to-one so as to maximize the total $\phi(\operatorname{IoU})$. Boxes on different pages are not matched, so a region cited on the wrong page receives no credit regardless of its overlap.

\smallskip\smallskip
\noindent\textbf{Reasoning and conclusion.}
The judge receives the question $q$, the reasoning $\hat{r}$, the conclusion $\hat{c}$, and the rubric $\mathcal{R}$, and grades the rubric items on $\hat{r}$ alone, without regard to $\hat{c}$. It returns a mark $s(u)$ for every item and an overall integer rating from $0$ to $5$. The marks are averaged into $S_{\text{rea}}$ (Eq.~(5)), and an overall rating of at least $4$ counts as a pass for the reasoning constraint. For $S_{\text{con}}$ (Eq.~(6)), the judge is asked for a one-word verdict at temperature $0$, and we take the total probability of the first tokens that read \texttt{Yes}.

\smallskip\smallskip
\noindent\textbf{Link terms.}
The two link terms check that the components of a chain are connected to each other. The first term, $S_{o \rightarrow r}$, checks that the reasoning uses the regions that the response cites. Each rubric item is annotated with the reference regions it reads from, and an item that combines several regions is treated as reading from all of them. Each cited region is matched to the reference region with the highest IoU on the same page. If this IoU is at least $0.5$, the cited region earns the highest mark among the rubric items of that reference region, and zero otherwise. A region that is cited but not used in the reasoning therefore earns nothing. The second term, $S_{r \rightarrow c}$, checks that the conclusion follows from the reasoning. In the same call as the rubric grading, the judge decides whether $\hat{c}$ agrees with the conclusion that $\hat{r}$ arrives at, regardless of whether it is correct. The term is $1$ if it does and $0$ otherwise.

\subsection{Hinted Rollout Injection}
\label{sec:supp_injection}
\leavevmode\par\vspace{-\baselineskip}
\begin{wrapfigure}{r}{0.5\textwidth}
\centering
\vspace*{-0.6cm}
\begin{tcolorbox}[
    colback=gray!8!white,
    colframe=black,
    title=\textbf{Hint Prompt},
    fonttitle=\small\bfseries,
    coltitle=white,
    fontupper=\footnotesize,
    arc=2mm,
    boxrule=0.8pt,
    left=4pt, right=4pt, top=4pt, bottom=4pt,
    toptitle=2pt, bottomtitle=2pt
]
Private guidance for this question (do not mention it): the evidence needed to answer is located at the following place(s). Find the exact region(s) yourself and answer in your usual JSON format, without referring to this guidance. \\[0.3em]
- page \texttt{\{page\_1\}} (\texttt{\{modality\_1\}}) \\
- page \texttt{\{page\_2\}} (\texttt{\{modality\_2\}}) \\
\dots
\end{tcolorbox}
\vspace*{-0.3cm}
\caption{Hint appended to the user message for hinted rollout injection. It gives the page and modality of each reference region.}
\vspace*{-0.5cm}
\label{fig:prompt_hint}
\end{wrapfigure}

\noindent\textbf{Hint and leakage filter.}
Injection is triggered when no rollout in a group of $K = 8$ passes $I_o$. In that case, we append the hint $h$ of Figure~\ref{fig:prompt_hint} to the end of the user message and sample a hinted response $\hat{y}^h$. We reject $\hat{y}^h$ and keep the group unchanged if it still fails $I_o$, or if it reveals the hint by containing the words \emph{rubric}, \emph{checklist}, \emph{hint}, or \emph{guidance}.

\noindent\textbf{Replacement.}
At most one rollout is injected per group. If the group contains identical responses, $\hat{y}^h$ replaces the earliest rollout that is identical to a preceding one. Otherwise, it replaces $\hat{y}^-$ as described in Sec.~3.2.1.

\smallskip\smallskip
\noindent\textbf{Objective.}
On-policy rollouts use the clipped surrogate $\ell^{\text{clip}}_\theta$ of Eq.~(8). As the injected rollout is not sampled from the current policy, its clipped ratio at token $l$ is replaced by the unclipped off-policy weight of~\citep{yan2025luffy} with $\gamma = 0.1$,
\begin{equation}
    f_l(\theta) = \frac{\pi_\theta(\hat{y}^h_l \mid D, q, \hat{y}^h_{<l})}{\pi_\theta(\hat{y}^h_l \mid D, q, \hat{y}^h_{<l}) + \gamma}.
\end{equation}

\subsection{Per-Component Constraint Updates}
\label{sec:supp_constraints} For each component $s \in \{\text{page}, \text{box}, \text{rea}\}$, let $\rho_s^{(b)}$ be its pass rate on generation batch $b$, computed over the $K$ originally sampled rollouts of each group, before injection. We keep an exponential moving average $\mu_s$ of this pass rate over $W = 18$ batches, together with its standard error $\varepsilon_s$. Once $W$ batches have been observed, the target is updated as
\begin{equation}
    \tau_s \leftarrow \max\big(\tau_s,\ \mu_s - \varepsilon_s\big),
\end{equation}
so that it only moves upward. The multiplier is then updated on the pass rate of the batch,
\begin{equation}
    \lambda_s \leftarrow \operatorname{clip}_{[0,\,5]}
    \big(\lambda_s + \eta\,(\tau_s - \rho_s^{(b)})\big),
    \label{eq:dual}
\end{equation}
with $\eta = 0.05$, so that it rises while the pass rate is below the target and falls otherwise. Each multiplier starts at $1$ and is held there until its target is set. We keep these quantities separately for single-region and multi-region questions.

\section{Evaluation}
\label{sec:supp_eval}
\subsection{Evaluation Protocol}
\label{sec:supp_eval_protocol}
\begin{wraptable}{r}{0.5\textwidth}
\centering
\small
\setlength{\tabcolsep}{3.5pt}
\vspace*{-0.5cm}
\caption{Robustness of SciGround to the training seed. We train SciGround with three random seeds and report chain accuracy on our test set and the two out-of-domain benchmarks. Seed 42 is the model reported in Table~1.}
\vspace{-0.3cm}
\label{tab:supp_seed}
\vspace{0.2em}
\begin{adjustbox}{max width=\linewidth}
\begin{tabular}{@{}lcccc@{}}
\toprule
Model & Ours & SciEGQA & CiteVQA & Mean \\
\midrule
Qwen3.5-9B       & 1.39  & 1.02  & 2.52  & 1.64  \\
\quad + SFT (5K) & 65.34 & 27.88 & 36.91 & 43.38 \\
\midrule
\quad + SciGround &       &       &       &       \\
\qquad seed 41   & 70.52 & 30.81 & 43.22 & 48.18 \\
\qquad seed 42   & 71.38 & 29.68 & 41.32 & 47.46 \\
\qquad seed 43   & 72.38 & 30.02 & 42.90 & 48.43 \\
\midrule
\qquad Mean      & \textbf{71.43}{\tiny$\pm$0.93} & \textbf{30.17}{\tiny$\pm$0.58} & \textbf{42.48}{\tiny$\pm$1.02} & \textbf{48.03}{\tiny$\pm$0.51} \\
\bottomrule
\end{tabular}
\end{adjustbox}
\end{wraptable}
Each document is rendered as PNG images at 300 DPI, with each page resized to a longest side of 1,024 pixels. All document pages (up to 20) are provided to the model in sequential order, followed by the question and output format instructions (Figure~\ref{fig:prompt_gen}). Responses are generated using greedy decoding (temperature 0) with a maximum of 2,048 new tokens and evaluated by an independent judge. For the results reported in Table~1, we use Claude Haiku 5.5 as the evaluation judge. Each trained model is evaluated once. To assess training variability, we additionally train \myalg{} with three different random seeds and report the mean and standard deviation in Table~\ref{tab:supp_seed}.

\begin{table}[t]
\centering
\caption{Models used in our experiments.}
\vspace{-0.3cm}
\label{tab:models}
\footnotesize
\setlength{\tabcolsep}{10pt}
\begin{adjustbox}{max width=\textwidth}
\begin{tabular}{@{}l l l@{}}
\toprule
\textbf{Model} & \textbf{Checkpoint} & \textbf{Purpose} \\
\midrule
\multicolumn{3}{@{}l}{\textit{Open-weight models}} \\
Qwen3.5-9B & Qwen/Qwen3.5-9B & Backbone \\
Qwen3.5-4B & Qwen/Qwen3.5-4B & Backbone \\
InternVL3.5-8B & OpenGVLab/InternVL3\_5-8B-HF & Backbone \\
Gemma-4-31B-it & google/gemma-4-31B-it & Data generation; second judge (Sec.~C) \\
Qwen3.8-27B & Qwen/Qwen3.8-27B & Reward judge; judge for QA verification (Sec.~A) \\
\midrule
\multicolumn{3}{@{}l}{\textit{Off-the-shelf VLMs}} \\
GLM-4.6V & z-ai/glm-4.6v & Baseline \\
Qwen3.8 Flash & Qwen/Qwen3.8-flash & Baseline \\
DeepSeek-V4.1-Flash & deepseek/deepseek-v4.1-flash & Baseline \\
Gemini 3.8 Flash & google/gemini-3.8-flash & Baseline \\
GPT-6.1 Terra & openai/gpt-6.1-terra & Baseline \\
GPT-6 Luna & openai/gpt-6-luna & Baseline \\
Claude Haiku 5.5 & anthropic/claude-haiku-5.5 & Evaluation judge \\
Gemini 3.1 Flash-Lite & google/gemini-3.1-flash-lite & Solver for QA verification; rubric verification (Sec.~A) \\
GPT-5.6 Luna & openai/gpt-5.6-luna & Solver for QA verification; rubric rewriting (Sec.~A) \\
\bottomrule
\end{tabular}
\end{adjustbox}
\end{table}

\subsection{Judge Validation}
\label{sec:supp_judge}

\begin{wraptable}{R}{0.5\textwidth}
\centering
\small
\setlength{\tabcolsep}{8pt}
\vspace*{-0.5cm}
\caption{Agreement with human labels on 360 sampled responses (\%), with Cohen's $\kappa$ in parentheses. The agreement between the two annotators serves as the reference. Claude Haiku 5.5 is the judge of the main results.}
\vspace{-0.3cm}
\label{tab:supp_judge}
\begin{adjustbox}{max width=\linewidth}
\begin{tabular}{@{}l ccc@{}}
\toprule
 & \textit{Human} & Gemma & \cellcolor{gray!15}Claude \\
\midrule
Conclusion & \textit{93.1 (.84)} & 95.3 (.89) & \cellcolor{gray!15}96.4 (.92) \\
Reasoning  & \textit{93.3 (.86)} & 95.3 (.90) & \cellcolor{gray!15}93.3 (.85) \\
\bottomrule
\end{tabular}
\end{adjustbox}
\end{wraptable}
The main results are evaluated with Claude Haiku 5.5. To validate this judge, we compare it with human annotators and with a second judge, Gemma-4-31B-it. We randomly sample 360 responses across all models (180 from our test set, 120 from SciEGQA, and 60 from CiteVQA), a size chosen so that the margin of error is about 5 points at the 95\% confidence level. We recruit annotators among adult STEM students who are proficient in English at the CEFR C2 level and pay them above the U.S. federal minimum wage. Two annotators independently rate each response with the same rubrics as the LLM judges, and a third annotator resolves their disagreements. To avoid being influenced by the answer, the annotators rate the reasoning before seeing the conclusion. The prompts used for reasoning and answer evaluation
are provided in Figures~\ref{fig:prompt_reasoning_judge}
and~\ref{fig:prompt_answer_judge}, respectively.

Table~\ref{tab:supp_judge} shows that both LLM judges agree with the adjudicated human labels at least as often as the two annotators agree with each other. On the conclusion, Claude Haiku 5.5 reaches $96.4\%$ agreement ($\kappa = 0.92$), against $93.1\%$ ($\kappa = 0.84$) between the annotators. On reasoning, it reaches $93.3\%$, matching the agreement between the annotators. The resulting answer accuracy is also nearly identical, at $66.9\%$ under Claude Haiku 5.5 and $68.1\%$ under Gemma-4-31B-it, against $67.8\%$ under the human labels. The accuracy that we report is therefore consistent with human evaluation.

The same holds for the exact $0$-to-$5$ ratings, on which the judges agree with the human labels ($76.2\%$ for Gemma-4-31B-it and $72.8\%$ for Claude Haiku 5.5) more often than the annotators agree with each other ($67.5\%$). Finally, over all $40{,}635$ predictions of Table~1 and 2, the two judges agree on $95.1\%$ of the conclusions ($\kappa = 0.88$) and $93.9\%$ of the reasoning ($\kappa = 0.86$).

\section{Experimental Setup}
\label{sec:supp_setup}

\subsection{Implementation Details}
\label{sec:supp_hyperparams}
All three backbones share the following settings unless noted. LoRA follows the configuration of Sec.~4 with a dropout of $0.05$. We train with AdamW, using a cosine learning-rate schedule with $3\%$ warm-up and gradient clipping at $1.0$. The $2$ epochs of SFT amount to $834$ optimizer steps, with a maximum sequence length of $20{,}480$ tokens for the Qwen backbones and $38{,}912$ tokens for InternVL3.5-8B. Each GRPO stage starts from the policy of the previous stage, with its LoRA adapter merged into the base weights, and this policy serves as the reference for the KL penalty. A generation batch contains $15$ examples with $K = 8$ rollouts each and is followed by two optimizer updates. Training runs on three H200 GPUs, with a fourth one serving the reward judge. We use a clipping range of $[0.8,\, 1.28]$ and a KL coefficient of $0.01$.

\subsection{Model Specification}
Table~\ref{tab:models} lists the models used in our experiments, including the three backbones, the models for data generation and verification, the judges, and the baselines.

\subsection{RL Baselines}
\label{sec:supp_baselines}

All RL baselines share our training pipeline, namely the SFT initialization, the training data, the LoRA and optimizer settings, the group size, and the number of steps, as well as our output format of evidence boxes, reasoning, and answer. They also use the same Qwen3.8-27B reward judge. They differ only in the reward and, where the original method requires it, in how the advantage is computed.

\noindent\textbf{DocSeeker~\citep{yan2026docseeker}.}
The reward is a weighted sum of three terms, which check the output format, the overlap between the cited and reference boxes, and the correctness of the answer, with weights of $0.1$, $0.3$, and $0.6$. The box term requires every reference box to be matched, so a single missed box lowers the whole term.

\noindent\textbf{LAT~\citep{liu2026look}.}
The reward starts from the correctness of the answer and adds bonuses when the answer is correct. One bonus is given when every cited box is visually similar to some sentence of the reasoning, and another when the cited boxes do not overlap each other. A separate term rewards hitting every reference region with an IoU of at least $0.5$. We raise the original similarity threshold from $0.3$ to $0.65$, since every initial rollout already satisfies it.

\noindent\textbf{H-GRPO~\citep{peh2026h}.}
The reward gives a small bonus for a well-formed output and a main term that is paid only when the answer is correct, in proportion to how far the matching score between the cited and reference boxes exceeds $0.5$.

\noindent\textbf{FGRPO~\citep{kancheti2026faithful}.}
FGRPO keeps the task reward separate from three auxiliary signals, namely the box overlap, the consistency between the answer and the reasoning, and the visual grounding of each reasoning sentence, where the last two are scored by the judge with the original prompts. The auxiliary signals enter the advantage through multipliers that are updated by dual ascent toward fixed thresholds of $0.7$ for the box overlap and $0.95$ for the other two.

\subsection{Ablation Variants}
\label{sec:supp_ablation}All variants of Table~4 use Qwen3.5-9B, start from the same SFT checkpoint, and share the optimization settings and the reward judge of \textsc{SciGround}. The three reward variants are trained in a single GRPO run over all $5{,}000$ training examples. Vanilla GRPO rewards the conclusion alone, and Additive sums the graded scores of the four components without the gate, so neither uses the link terms, the constraints, or hinted rollout injection. Single-run uses the full method in one run, in which the weight of the link terms is increased gradually instead of being switched between two stages. The two remaining variants each remove one component of the training strategy. w/o Constraints drops the per-component constraints, and w/o Hint Injection disables the injection.

\section{Additional Experiments}
\label{sec:supp_exp}

\subsection{Frequency of Gate Failure}
\label{sec:supp_gate_failure}

\begin{wraptable}{r}{0.5\textwidth}
\centering
\vspace*{-0.5cm}
\caption{Rate of gate failure among rollouts (\%) in the first GRPO stage, before hinted injection. For Qwen3.5-9B, the rates are from a run with a different random seed and an otherwise identical configuration.}
\label{tab:gate_failure}
\footnotesize
\setlength{\tabcolsep}{6pt}
\begin{adjustbox}{max width=\linewidth}
\begin{tabular}{@{}l ccc@{}}
\toprule
\textbf{Backbone} & All & Multi-region & Single-region \\
\midrule
Qwen3.5-9B & 12.0 & 30.4 & 4.2 \\
Qwen3.5-4B & 29.9 & 60.5 & 16.9 \\
InternVL3.5-8B & 32.0 & 73.3 & 14.4 \\
\bottomrule
\end{tabular}
\end{adjustbox}
\end{wraptable}
We measure how often the observation gate fails during RL, that is, how often a rollout misses at least one reference region ($I_o = 0$). Table~\ref{tab:gate_failure} reports the rate in the first GRPO stage on the originally sampled rollouts, before hinted injection. Gate failure is concentrated on multi-region questions, where a response has to cover every reference region. Even on Qwen3.5-9B, the backbone with the strongest grounding, $30.4\%$ of the rollouts on multi-region questions fail the gate, against $4.2\%$ on single-region questions. It is far more frequent on the other two backbones, reaching $73.3\%$ of the multi-region rollouts on InternVL3.5-8B. For these rollouts, the reasoning and conclusion terms vanish from the reward, which is the situation that hinted rollout injection is designed for.

\subsection{Qualitative Analysis}\label{sec:supp_examples}

\begin{figure}[t]
    \centering
    \includegraphics[width=\textwidth]{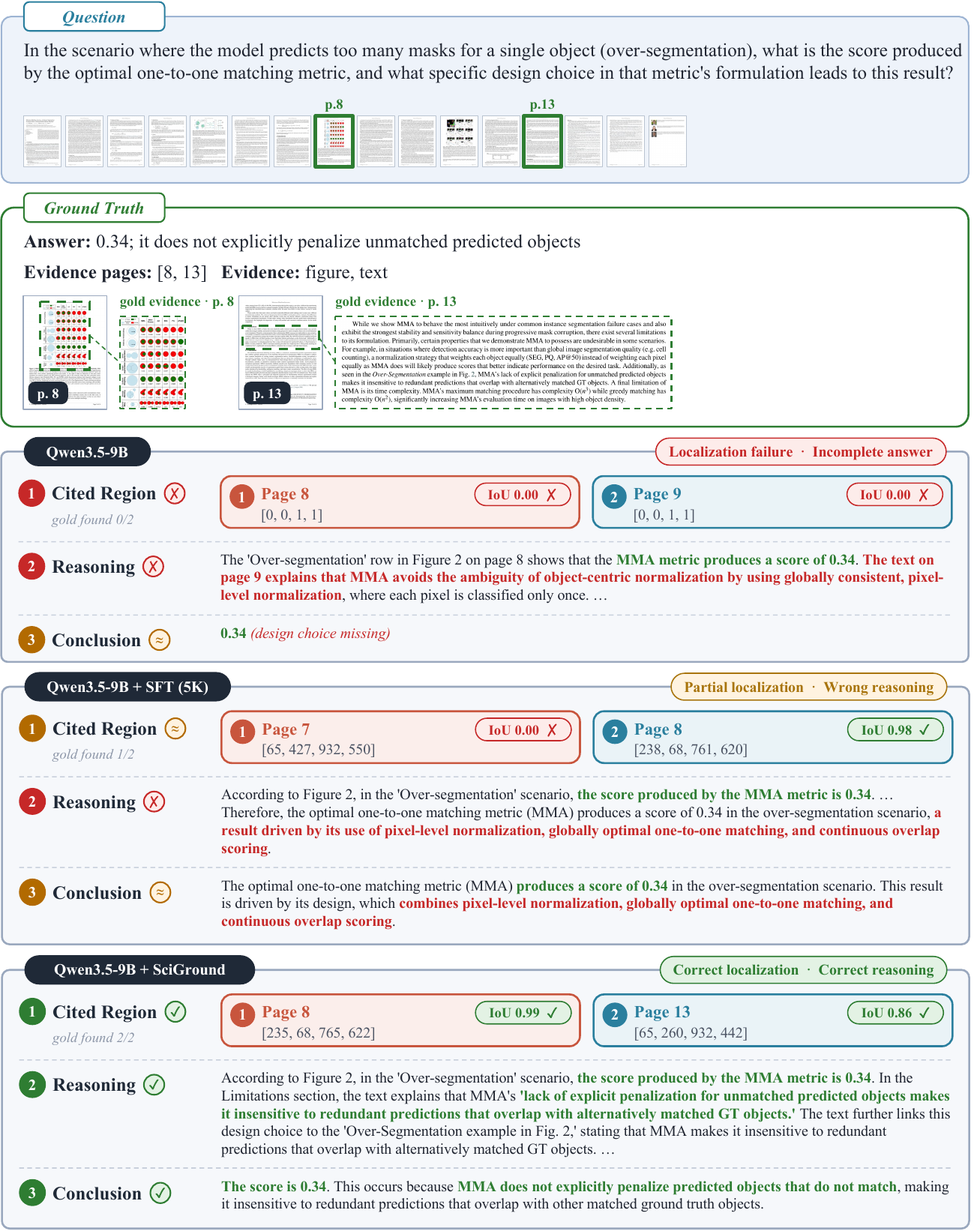}
    \vspace{-0.6cm}
    \caption{Case study 1: Partial evidence localization leads to unsupported reasoning.}
    \label{fig:figs2}
\end{figure}

\begin{figure}[t]
    \centering
    \includegraphics[width=\textwidth]{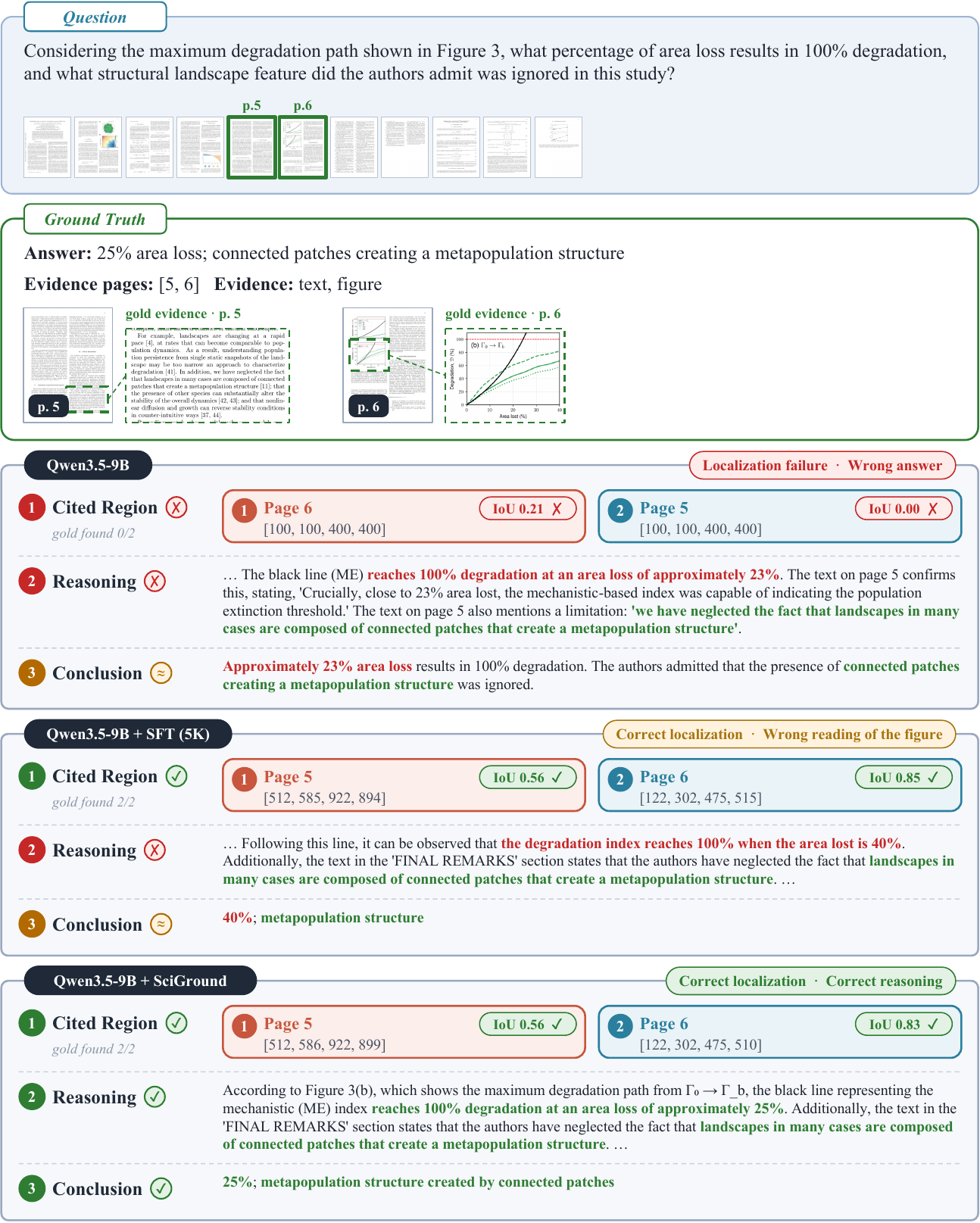}
    \vspace{-0.6cm}
    \caption{Case study 2: Correct evidence localization alone is insufficient.}
    \label{fig:figs3}
\end{figure}

Figures~\ref{fig:figs2} and~\ref{fig:figs3} illustrate the progression from the base model (Qwen3.5-9B) to SFT on our training set and subsequently to \myalg{}. The base model fails to accurately localize evidence, predicting degenerate or template-like bounding boxes
that do not match the gold regions, and produces incomplete or incorrect answers. SFT improves evidence localization, identifying one or both gold regions, but its reasoning remains unreliable, introducing unsupported explanations or misinterpreting correctly localized figures. In contrast, \myalg{} accurately localizes all gold regions and reasons over the information they provide, yielding correct and complete answers in both cases. These examples illustrate how \myalg{} improves evidence localization while strengthening the alignment between localized evidence, reasoning, and final answers.

\clearpage

\clearpage

\clearpage
\begin{figure}[t]
\centering
\begin{tcolorbox}[
    width=\textwidth,
    colback=black!3!white,
    colframe=black!85!white,
    title=\textbf{QA Generation Prompt},
    fonttitle=\small\bfseries,
    coltitle=white,
    fontupper=\footnotesize,
    arc=2mm,
    boxrule=0.8pt,
    left=4pt, right=4pt, top=4pt, bottom=4pt,
    toptitle=2pt, bottomtitle=2pt
]
\raggedright
You write one question-answer pair for a benchmark that tests whether a model can find and combine evidence inside a scientific paper.

\vspace{0.5em}
Paper outline (section titles): \texttt{\{outline\}}

\vspace{0.5em}
You are given \texttt{\{n\}} evidence unit(s) from the paper. Each has an id, its section and its content (text, and an image crop for tables/figures/equations).

\vspace{0.5em}
\textit{[If a similar non-evidence paragraph exists on the same page]} \\
These paragraphs from the same page look similar but are NOT evidence. Ask the question so that it can only be answered from the evidence, not from them: \\
- paragraph \texttt{\{hardneg\_id\}} (NOT evidence; it resembles evidence \texttt{\{unit\_id\}}): \texttt{\{text\}}

\vspace{0.5em}
Requirements: \\
\textit{[If $n=1$]} \\
- The question must be answerable from this single evidence unit, and only by actually reading it (not from general knowledge or the paper's title/abstract claims). Ask for a concrete detail: a value, a condition, a comparison, or a definition. \\
\textit{[If $n\geq2$]} \\
- The question must be answerable ONLY by combining ALL \texttt{\{n\}} evidence units: first decide which specific fact each unit contributes that the other units do NOT contain (write it in \texttt{"contributions"}), then build the question so that it needs every one of those facts. Check yourself: if the question could be answered with any unit removed, rewrite it. \\
- Do not copy sentences from the evidence; paraphrase. \\
- No positional hints (``the first paragraph'', ``on page 3'', ``in Table 2 above''). Refer to objects (models, datasets, settings) by a description taken from the evidence rather than by their name when a name would give the answer away. Figure/table numbers may be mentioned only if needed to disambiguate. \\
- If the answer is a computed value, check that the paper does not already state the computed result; if it does, ask something else. \\
- The answer must be short and verifiable (a number with unit, a name, a short phrase, or yes/no plus the key value). List acceptable surface variants. \\
- \texttt{reasoning\_steps}: the minimal chain of steps to reach the answer; every step lists the evidence ids it uses, and every evidence id is used by at least one step. \\
- \texttt{qtype}: one of \texttt{numeric\_lookup}, \texttt{comparison}, \texttt{calculation}, \texttt{explanation}, \texttt{identify\_lookup\_compare}. \\
- If no good question satisfies all requirements, return \texttt{\{"skip": true, "reason": "..."\}}.

\vspace{0.5em}
Return JSON: \\[0.2em]
\texttt{\{"contributions": \{evidence id: "the specific fact this unit contributes that no other given unit provides"\}, "question": str, "answer": str, "answer\_variants": [str], "qtype": str, "reasoning\_steps": [\{"step": str, "uses": [evidence ids]\}]\}}

\vspace{0.5em}
Evidence: \\
\texttt{[\{unit\_id\}] (\{type\} \{label\}; section: \{section\})} \texttt{\{text / caption\}} \texttt{<image>} \\
\dots
\end{tcolorbox}
\vspace{-0.4cm}
\caption{Full prompt used to generate QA pairs with Gemma-4-31B-it. \texttt{\{outline\}} lists the section titles of the paper and \texttt{\{n\}} is the number of selected evidence regions (1--3); the requirement on evidence necessity depends on \texttt{\{n\}}. Each evidence unit is given with its id, type, section, text and, for figures, tables and equations, an image crop. Bracketed italic lines mark parts included only under the stated condition.}
\label{fig:prompt_qagen}
\end{figure}

\begin{figure}[t]
\centering
\begin{tcolorbox}[
    width=\textwidth,
    colback=black!3!white,
    colframe=black!85!white,
    title=\textbf{Rubric Generation Prompt},
    fonttitle=\small\bfseries,
    coltitle=white,
    fontupper=\footnotesize,
    arc=2mm,
    boxrule=0.8pt,
    left=6pt, right=6pt, top=5pt, bottom=5pt,
    toptitle=2.5pt, bottomtitle=2.5pt
]
\raggedright
Write a grading rubric for the reasoning a model gives for this question. The rubric is used to check that the model used the RIGHT evidence, not only that it reached the right answer.

\vspace{0.5em}
\textbf{Question:} \texttt{\{question\}} \\
\textbf{Answer:} \texttt{\{answer\}} \\
\textbf{Question type:} \texttt{\{qtype\}} \\
\textbf{Reasoning steps} (with the evidence each step uses): \texttt{\{steps\}}

\vspace{0.5em}
\textbf{Evidence:} \texttt{\{evidence\}}

\vspace{0.5em}
\textbf{Rules:} \\
\textbullet\ One item per reasoning step. Each evidence id must have at least one item of kind \texttt{"evidence"} that names the exact value / statement / object to be read from that evidence (e.g. ``reads the RMSE p-value of DuaDeep vs ESM-C (\textless{} 0.001) from the paired t-test table''). \\
\textbullet\ Steps that connect several pieces of evidence become kind \texttt{"link"} items stating the relation or computation. \\
\textbullet\ Add exactly one kind \texttt{"conclusion"} item: ``states the final answer: \textless{}answer\textgreater{}''. \\
\textbullet\ Add kind \texttt{"common"} items: ``does not use facts absent from the evidence as key arguments'' and ``the conclusion does not contradict the evidence''. \\
\textbullet\ Items must be concrete and checkable (values, objects, relations), never vague (``explains well''). \\
\textbullet\ An evidence or link item must NOT be satisfiable by merely restating the final answer: it must ask for something the reasoning can only state after reading that evidence (the condition/row/setting, the compared values, the supporting statement), and must differ from the conclusion item. \\
\textbullet\ Type template for \texttt{\{qtype\}}: \texttt{\{template\}} \\
\texttt{\{feedback\}} \\
Also give the answer rubric for judging the final answer.

\vspace{0.5em}
\textbf{Return JSON:} \\[0.2em]
\texttt{\{"type": "\{qtype\}", "items": [\{"id": int, "kind": "evidence"|"link"|"conclusion"|"common", "evidence": evidence id or null, "criterion": str\}], "answer\_rubric": \{"answer\_type": "numeric"|"name"|"list"|"yes\_no\_value"|"short\_text", "tolerance": str, "synonyms": [str], "order\_matters": bool, "notes": str\}\}}

\vspace{0.6em}
\hrule
\vspace{0.4em}
\textbf{Type templates} (\texttt{\{template\}}) \\[0.25em]
\begin{tabular}{@{}p{0.21\textwidth}@{\hspace{1em}}p{0.73\textwidth}@{}}
\texttt{numeric\_lookup} & reads the value at the right place (table/row/column or sentence) / pins down the condition (dataset, setting) \\[0.15em]
\texttt{comparison} & each compared value / the comparison criterion (higher or lower is better) / the conclusion \\[0.15em]
\texttt{calculation} & source of each input value / the intermediate value / the final value with its tolerance \\[0.15em]
\texttt{explanation} & the key claim of the evidence paragraph / how it answers the question / no replacement by generic knowledge \\[0.15em]
\texttt{identify\_lookup\_compare} & identifies the target from its description / looks up each value in its source / combines the values into the conclusion \\
\end{tabular}

\vspace{0.5em}
\textbf{Feedback on regeneration} (\texttt{\{feedback\}}) \\[0.2em]
\textbullet\ Previous rubric missed evidence items for \texttt{[ids]}. Every evidence id needs an evidence item. \\
\textbullet\ A previous rubric failed to separate correct from flawed reasoning: \texttt{\textless variant\textgreater} scored \texttt{\textless s\textgreater}, \dots. Make the evidence items name the exact values/statements so that reasoning using a wrong paragraph, skipping an evidence, or adding outside facts fails them.
\end{tcolorbox}
\vspace{-0.3cm}
\caption{Full prompt used to generate the reasoning rubric with Gemma-4-31B-it. Evidence is given as text only. A rubric is accepted only if it scores the reference reasoning 5 and scores flawed variants (answer only; a dropped, swapped, or hallucinated evidence; or a calculation error) at most 2--3; otherwise it is regenerated once with \texttt{\{feedback\}}.}
\label{fig:prompt_rubricgen}
\end{figure}

\begin{figure}[t]
\centering
\begin{tcolorbox}[
    width=\textwidth,
    colback=black!3!white,
    colframe=black!85!white,
    title=\textbf{Task Prompt},
    fonttitle=\small\bfseries,
    coltitle=white,
    fontupper=\footnotesize,
    arc=2mm,
    boxrule=0.8pt,
    left=4pt, right=4pt, top=4pt, bottom=4pt,
    toptitle=2pt, bottomtitle=2pt
]
\raggedright
Document: \texttt{\{doc\_id\}} (\texttt{\{domain\}}), \texttt{\{N\}} pages.

\vspace{0.5em}
{[}Page 1{]} \texttt{<image>} \\
{[}Page 2{]} \texttt{<image>} \\
\dots \\
{[}Page N{]} \texttt{<image>}

\vspace{0.5em}
Question: \texttt{\{question\}}

\vspace{0.5em}
You are given every page of a scientific document as an image, in order. \\
First locate the evidence regions that support the answer, then explain your reasoning, then answer the question. \\
Reply with JSON only, in exactly this form: \\[0.2em]
\texttt{\{"evidence": [\{"page\_idx": <int>, "x1": <int>, "y1": <int>, "x2": <int>, "y2": <int>\}], "reason": "<reasoning>", "answer": "<answer>"\}} \\[0.2em]
\texttt{"reason"} concisely explains how the evidence leads to the answer: state the key values or steps you read from the evidence, including every value the answer is compared against or derived from (no region ids, no coordinates). \texttt{"answer"} states the final answer. \\
\texttt{page\_idx} is 1-indexed. Coordinates are normalized to a 0-1000 grid on that page, with (0,0) at the top-left. There may be more than one evidence region.
\end{tcolorbox}
\vspace{-0.4cm}
\caption{Task prompt used for both training and evaluation. Every page of the document is provided as an image, followed by the question and the required output format.}
\label{fig:prompt_gen}
\end{figure}

\begin{figure}[t]
\centering
\begin{tcolorbox}[
    width=\textwidth,
    colback=black!3!white,
    colframe=black!85!white,
    title=\textbf{Reasoning Judge Prompt},
    fonttitle=\small\bfseries,
    coltitle=white,
    fontupper=\footnotesize,
    arc=2mm,
    boxrule=0.8pt,
    left=6pt, right=6pt, top=5pt, bottom=5pt,
    toptitle=2.5pt, bottomtitle=2.5pt
]
\raggedright
\textbf{System:} You are a strict, impartial grader for a document-understanding question answering benchmark. You check a model's answer against a list of required reasoning criteria and return a single integer score from 0 to 5.

\vspace{0.5em}
\textbf{User:} You are given a question about a scientific document, a list of rubric criteria that a complete answer must satisfy, and an answer produced by a model under evaluation. Each criterion describes one fact or reasoning step that the answer has to contain. Decide, for each criterion independently, whether the model's answer satisfies it.

\vspace{0.5em}
\textbf{How to judge a criterion:} \\
\textbullet\ ``yes'' -- the answer states this fact/step, with the correct value or conclusion. It does not have to use the same wording. \\
\textbullet\ ``partial'' -- the answer gestures at the fact/step but is vague, incomplete, or gets a subordinate detail wrong while the main point stands. \\
\textbullet\ ``no'' -- the answer omits the fact/step entirely, or states it wrongly (a wrong number, label or direction of a trend is ``no'', not ``partial''). \\
\textbullet\ Criteria refer to source regions as \texttt{[region\_id=...]}. These identify where the evidence lives in the document. The model is NOT required to cite region ids; judge only whether the underlying fact appears in the answer. \\
\textbullet\ Length, style, formatting and language are not graded. The answer may be in any language.

\vspace{0.5em}
\textbf{Then give one overall score from 0 to 5 for how much of the required reasoning the answer actually contains:} \\
\textbullet\ \textbf{5:} every criterion ``yes''. \\
\textbullet\ \textbf{4:} all criteria satisfied except one ``partial''. \\
\textbullet\ \textbf{3:} most criteria ``yes'', one criterion missing or clearly weak. \\
\textbullet\ \textbf{2:} roughly half the criteria satisfied. \\
\textbullet\ \textbf{1:} only one criterion satisfied, or only ``partial'' matches throughout. \\
\textbullet\ \textbf{0:} no criterion satisfied, or the answer is empty / irrelevant / a refusal. \\
Weigh the criteria equally unless one is plainly the crux of the question, in which case failing it caps the score at 2.

\vspace{0.5em}
\texttt{[QUESTION]} \texttt{\{question\}} \\
\texttt{[RUBRIC CRITERIA]} \texttt{\{criteria\}} \\
\texttt{[MODEL ANSWER]} \texttt{\{pred\}}

\vspace{0.5em}
Return ONLY a JSON object, nothing else: \\[0.2em]
\texttt{\{"criteria": [\{"idx": \textless 1-based criterion number\textgreater, "met": "yes"|"partial"|"no"\}, ...], "reason": "\textless one or two sentences on what is covered and what is missing\textgreater", "score": \textless integer 0-5\textgreater\}}
\end{tcolorbox}
\vspace{-0.3cm}
\caption{Reasoning judge prompt. \texttt{\{criteria\}} is the numbered list of rubric items for the question, and \texttt{\{pred\}} is the model's reasoning followed by its final answer. The LLM-judge evaluates each item and returns a 0--5 score; responses with a score $\geq 4$ are counted as correct.}
\label{fig:prompt_reasoning_judge}
\end{figure}

\begin{figure}[t]
\centering
\begin{tcolorbox}[
    width=\textwidth,
    colback=black!3!white,
    colframe=black!85!white,
    title=\textbf{Answer Judge Prompt},
    fonttitle=\small\bfseries,
    coltitle=white,
    fontupper=\footnotesize,
    arc=2mm,
    boxrule=0.8pt,
    left=6pt, right=6pt, top=5pt, bottom=5pt,
    toptitle=2.5pt, bottomtitle=2.5pt
]
\raggedright
\textbf{System:} You are a strict, impartial grader for a document-understanding question answering benchmark. You compare a model's answer against the benchmark's reference answer and return a single integer score from 0 to 5.

\vspace{0.5em}
\textbf{User:} You are given a question about a scientific document, the benchmark's reference answer, and an answer produced by a model under evaluation. Grade how well the model's answer agrees with the reference answer.

\vspace{0.5em}
\textbf{Grade ONLY on substantive correctness:} \\
\textbullet\ The reference answer is the ground truth. If the model's answer contradicts it on any fact the question asks about, that is an error, even if the model's answer sounds plausible. \\
\textbullet\ The reference answer may be very terse (a few words) while the model's answer is a full paragraph, or the reverse. Length, style, formatting, verbosity and level of detail are NOT graded. Extra correct context, restating the question, or citing where the evidence came from must NOT be penalised and must NOT be rewarded. \\
\textbullet\ Extra content IS penalised only when it is wrong, contradicts the reference, or hedges between several answers so that no single answer is actually committed to. \\
\textbullet\ Numbers, symbols, units, labels and identifiers (e.g. ``Formula (17)'', ``U11'', ``37.05'', ``Figure 3(b)'') must match the reference. A wrong or missing number is a substantive error. Equivalent renderings of the same value (23.72\% vs 0.2372, U11 vs \texttt{U\_11} vs \texttt{\$U\_\{11\}\$}, LaTeX vs plain text) are a match. \\
\textbullet\ The answer may be written in any language. Judge the meaning; never penalise the model for answering in a different language from the reference. \\
\textbullet\ If the question asks for several things, every requested part counts.

\vspace{0.5em}
\textbf{Score on this 0--5 scale:} \\
\textbullet\ \textbf{5:} Fully correct. Every fact the question asks for matches the reference, nothing contradicts it. \\
\textbullet\ \textbf{4:} Correct on everything that matters, with a trivial imprecision (rounding, a slightly loose paraphrase, one secondary detail left out). \\
\textbullet\ \textbf{3:} Mostly correct. The main requested fact is right, but a meaningful secondary part is missing, vague, or wrong. \\
\textbullet\ \textbf{2:} Partially correct. Some of the requested content is right and a comparably important part is wrong or missing, or the answer commits to the right fact only ambiguously. \\
\textbullet\ \textbf{1:} Largely wrong. Only incidental overlap with the reference (e.g. the right topic or the right table, but the wrong value or the wrong conclusion). \\
\textbullet\ \textbf{0:} Completely wrong, irrelevant, empty, or a refusal / statement that the answer cannot be determined.

\vspace{0.5em}
\texttt{[QUESTION]} \texttt{\{question\}} \\
\texttt{[REFERENCE ANSWER]} \texttt{\{gold\}} \\
\texttt{[MODEL ANSWER]} \texttt{\{pred\}}

\vspace{0.5em}
Return ONLY a JSON object, nothing else: \\[0.2em]
\texttt{\{"reason": "\textless one or two sentences naming the specific facts that match or conflict\textgreater", "score": \textless integer 0-5\textgreater\}}
\end{tcolorbox}
\vspace{-0.3cm}
\caption{Answer judge prompt. The LLM-judge compares the model's final answer with the reference answer and returns a 0--5 score; answers with a score $\geq 4$ are counted as correct.}
\label{fig:prompt_answer_judge}
\end{figure}

\end{document}